\documentclass{article}
\usepackage{iclr2027_conference,times}

\usepackage{amsmath}
\usepackage{amssymb}
\usepackage{graphicx}
\usepackage{wrapfig}
\usepackage{subcaption}
\usepackage{booktabs}
\usepackage{multirow}
\usepackage{array}
\usepackage{float}
\usepackage{placeins}
\usepackage{hyperref}
\usepackage{url}
\usepackage{xcolor}

\newcommand{\papertitle}{SeDo: Learning to Reason Implicitly Improves \\ Explicit Reasoning on Harder Problems}
\title{\papertitle}
\author{Working draft --- \today}

\usepackage{needspace}
\iclrfinalcopy
\author{%
  Yupei Du\textsuperscript{1}, Yuekun Yao\textsuperscript{2},
  Michael Sullivan\textsuperscript{1}, Philipp Mondorf\textsuperscript{3},
  Alexander Koller\textsuperscript{1,4}\\[3pt]
  \textsuperscript{1}Saarland University\qquad
  \textsuperscript{2}Ohio State University\\
  \textsuperscript{3}LMU Munich \& MCML\qquad
  \textsuperscript{4}MPI for Informatics\\[2pt]
  {\small\normalfont Correspondence to: Yupei Du (yudo@lst.uni-saarland.de)\qquad Code: \href{https://github.com/Yupei-Du/sedo}{github.com/Yupei-Du/sedo}}}
\hypersetup{hidelinks,
  pdftitle={SeDo: Learning to Reason Implicitly Improves Explicit Reasoning on Harder Problems},
  pdfauthor={Yupei Du, Yuekun Yao, Michael Sullivan, Philipp Mondorf, Alexander Koller}}

\begin{document}
\maketitle
\lhead{Preprint}

\begin{abstract}

Large language models (LLMs) trained on chain of thoughts (CoT) of
simpler problems often struggle with harder problems
that require extrapolating familiar reasoning steps to longer horizons.
We analyze how Transformers use an increasingly longer CoT and identify two challenges: 
to predict the next step, 
a model needs to retrieve relevant results from earlier positions
and infer omitted results needed for the current step. 
On harder problems, both become more challenging:
longer CoTs make retrieval harder, and 
give models more opportunities to skip needed intermediate steps. 
\emph{We propose to address both challenges 
by training models to reason implicitly} from incomplete CoTs. 
Concretely, we introduce step dropout (SeDo),
which trains models on both complete CoTs and CoTs with randomly omitted steps. 
Complete CoTs teach models the individual reasoning steps, while  
incomplete CoTs encourage them to 
perform several of these steps in a single forward pass. 
As a result, SeDo trains models to infer omitted steps when needed 
and encourages them to retrieve existing earlier steps more accurately. 
Across five models and four tasks,
SeDo makes implicit multi-step reasoning substantially easier to learn
and improves generalization to harder problems.
Our analyses show that SeDo indeed mitigates both challenges:
given complete and correct CoT prefixes,
SeDo models retrieve earlier intermediate results more accurately 
and predict later steps better; and 
when a needed intermediate result is absent,
they compute it internally and then use it for later steps.
Finally, we show that 
more implicit computation improves explicit reasoning beyond SeDo:
in looped LLMs, more loops improve single-step accuracy within a CoT,
even on calculations they solve perfectly
in isolation with one loop.

\end{abstract}

\section{Introduction}

Large language models (LLMs) have achieved impressive performance
on mathematical and symbolic reasoning tasks, 
often through Chain-of-Thought (CoT;~\citealp{nye2021scratchpads,wei2022chain}). 
However, controlled studies have broadly shown that 
models trained on simpler instances of a task can struggle with harder ones,
even though these only require composing familiar steps over longer horizons~%
\citep{anil2022exploring,shojaee2025illusion,malek2025frontier,sinha2026illusion,zhou2023algorithms}.
Because training data cannot cover problems of arbitrary complexity,
it is important for models to learn skills that 
generalize beyond the limited set of problems seen during training. 

Why do models that reliably solve simpler problems with CoT
fail on harder ones that require more steps?
To answer this, we consider how Transformers use CoTs.
Unlike a recurrent network, which passes its state directly to the next token,
a standard Transformer accesses earlier information
only by attending to the keys and values of earlier positions.
Therefore, besides performing the step itself,
a CoT step involves two operations
to obtain the results it needs:
\emph{retrieving} them from the keys and values of earlier CoT positions,
and \emph{implicitly inferring} them if they are not written.
For example, to compute $C = B - 1$,
the model needs to retrieve the value of $B$,
which may have been written many steps earlier,
or infer it if it skipped the step that computes it.
On harder problems, both operations become challenges for generalization:
retrieval is more difficult because the CoTs are longer,
and models have more chances to skip needed intermediate steps.

\begingroup
\setlength{\columnsep}{6pt}
\setlength{\intextsep}{3pt}
\setlength{\abovecaptionskip}{4pt}
\begin{wrapfigure}{r}{0.375\textwidth}
    \centering
    \includegraphics[width=\linewidth]{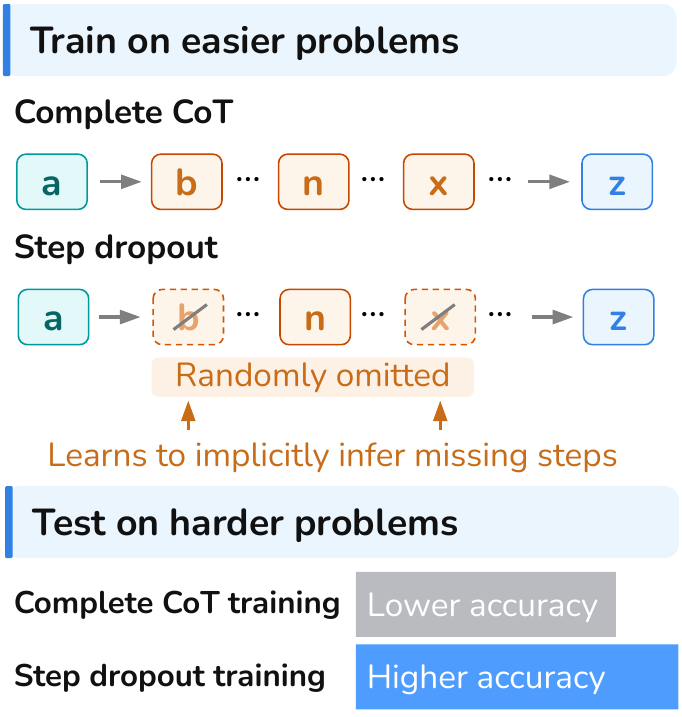}
    \caption{
        Step dropout randomly omits CoT steps during training.
        To predict later steps, the model needs to retrieve the results
        the omitted steps depend on, and infer these steps.
    }
    \label{fig:sedo-overview}
\end{wrapfigure}

We propose to address both challenges
by training models to reason more implicitly,
i.e., to perform more steps in a single forward pass.
For example, suppose $B = A \times 2$ and $C = B - 1$.
To predict $C$ directly from $A$ without writing $B$,
the model needs to retrieve $A$ and infer $B$.
Learning such predictions trains both operations.
It directly trains the model to infer results that are not written.
It also improves retrieval:
since the retrieved $A$ goes through multiple computations to obtain $C$,
an error in retrieving it produces a stronger learning signal for reducing the error.  
This also helps when all steps are written, 
and we explain this in more detail in Appendix~\ref{app:retrieval-model}.
Notably, this parallels how humans learn to generalize:
learning to perform more steps mentally helps students 
solve harder problems that rely on these steps%
~\citep{cooper1987effects,taatgen2013nature}.

However, multi-step implicit reasoning is hard to learn directly.
For example, \citet{yao2025implicit} find that the data required
for multi-hop reasoning grows exponentially with the number of hops.
Inspired by prior work showing that models learn new skills more easily
by building on what they already know%
~\citep{deng2024internalize,prakash2024finetuning,du2025rote}, 
we introduce \emph{step dropout} (SeDo),
which trains the model to predict CoT steps at multiple horizons:
the model is trained on a mixture of
complete CoTs and CoTs with steps omitted with probability $p$
(Figure~\ref{fig:sedo-overview}).
Here, complete CoTs provide dense supervision to teach the model each step,
and incomplete CoTs train it to reason over multiple steps implicitly.
We describe SeDo in more detail in Appendix~\ref{app:sedo-method}.

\emph{SeDo makes implicit reasoning substantially easier to learn}.
On DEPO~\citep{allenzhu2025physics41}, a controlled multi-hop task,
it substantially outperforms answer-only training across two architectures,
as well as iCoT-SI~\citep{deng2024internalize},
a method specifically developed to internalize CoTs.
\emph{SeDo also improves explicit reasoning on harder problems}.
Across three base models and three reasoning tasks,
it outperforms standard CoT training (Full) in every OOD setting we test.
For example, after training on math word problems from GSM-$\infty$~\citep{zhou2025gsminfinite}
that require 16--25 arithmetic operations,
Qwen3-1.7B trained with SeDo solves $66.2\%$ of problems requiring 41--60 operations,
compared with $43.9\%$ with Full.
SeDo also outperforms
token-level dropping and masking~\citep{chen2024masked}.
Moreover, it works when correct CoTs are unavailable:
when training on verified solutions generated by the model itself,
SeDo still outperforms Full.

\par\endgroup

Our analyses further confirm the existence of both challenges, 
i.e., harder retrieval and skipped intermediate steps, 
and that SeDo mitigates them.
With complete and correct CoT prefixes,
SeDo models predict later steps more accurately than Full,
and the values of earlier results are also easier to decode from them.
When a required intermediate step is omitted from the CoT,
linear probes can decode its result from the hidden states of SeDo models,
and erasing this result with LEACE~\citep{belrose2023leace}
lowers the accuracy of later steps that use it, while random erasure does not.
We further show that
more implicit computation also helps explicit reasoning without SeDo:
in looped LLMs, using more loops improves both answer-only multi-step arithmetic
and the accuracy of single steps within a CoT,
even on calculations the models solve perfectly in isolation with a single loop.

In summary, we train models to reason implicitly from CoTs with omitted steps.
This improves generalization to harder problems
even when models can write out every step at test time,
suggesting that \emph{learning to reason more implicitly 
improves explicit reasoning on harder problems}.

\section{Related work}
\label{sec:related_work}

\paragraph{Implicit reasoning.}
Recent work has studied whether and how language models reason implicitly,
without producing intermediate tokens.
\citet{yang2024latentmultihop} show that models can internally recall
and use intermediate entities to solve some multi-hop questions. 
However, multi-hop performance can be influenced by shortcuts
such as entity co-occurrence.
Controlling for these confounds, \citet{yang2025socrates} find that
models can still perform implicit reasoning,
but success rates vary substantially across relations.
Moreover, \citet{yao2025implicit} show in controlled settings
that the amount of training data required for $k$-hop reasoning
grows exponentially with $k$,
though curriculum learning can substantially reduce this requirement.

Using CoT to learn implicit reasoning has also been studied.
Some approaches distill explicit reasoning into implicit reasoning models.
\citet{deng2023implicit} distill a teacher's CoT hidden states into a student model,
while \citet{yu2024system2} train on
filtered input-answer pairs generated by CoT reasoning.
Alternatively, \citet{deng2024internalize} progressively remove
CoT tokens during training.
Continuous-CoT methods instead feed the previous step's
final hidden state back into the model,
rather than the embedding of a decoded token~\citep{hao2024coconut,shen2025codi},
and \citet{gurung2026litereason} replace randomly selected CoT sentences
with continuous latent tokens.
\citet{wei2026simcot} further add step-level supervision
to stabilize training with longer latent sequences.
These works mostly aim to eliminate discrete intermediate tokens.
In contrast, we train models to perform more reasoning internally
within a single forward pass 
while continuing to generate and use discrete CoT steps. 

\paragraph{Learning with fewer reasoning tokens.}

A closely related procedure was used by \citet{su2024dualformer}, 
which uses random step dropout to enable fast and slow reasoning modes. 
We instead ask a different problem: 
whether dropping steps teaches models to reason implicitly, 
and whether this improves explicit reasoning on harder problems.
To separate implicit reasoning from skipping unnecessary steps,
we use DEPO, where every omitted step is needed for the answer
(\S\ref{sec:implicit_reasoning}),
and linear probes that decode omitted results (\S\ref{subsec:probing}).
Moreover, \citet{liu2024skipsteps} iteratively train on generated
shorter traces and observe generalization improvements.
However, their warm-start procedure uses manually constructed shorter solutions,
which often merge multiple steps into a single one instead of omitting them 
(e.g., merging two single-digit additions into one),
or remove steps that cancel out (e.g., turning right and then left).
Thus, fewer written steps need not mean less explicit reasoning.
In contrast, SeDo omits steps whose results are needed later,
so the model needs to compute them implicitly.
Importantly, we also show that predictions from complete CoT prefixes
are more accurate (\S\ref{subsec:history_predictions}).
Besides shortening traces, \citet{chen2024masked} show that masking
individual CoT tokens improves mathematical reasoning.
In contrast, we omit whole steps as the unit of reasoning, 
since our goal is to implicitly perform multiple steps. 

\section{Multi-horizon prediction improves implicit reasoning}\label{sec:implicit_reasoning}

Predicting a result $k$ steps ahead, without writing the intermediate steps in CoT,
requires performing $k$ steps in a single forward pass.
Answer-only training only trains the longest horizon,
i.e., predicting the final answer directly from the problem.
This is difficult, because models need to learn all steps together
without intermediate supervision%
~\citep{wen2025sparse,altabaa2025cotinformation,hanneke2026samplecomplexity}.
In contrast, standard CoT trains models at the shortest horizon,
i.e., predicting the next step.
This makes individual steps easy to learn,
but models never need to perform multiple steps implicitly.
Our key intuition is that \emph{models can learn longer implicit computations
more easily by building on shorter ones they have already learned.}
In line with this, \citet{yao2025implicit} show that a curriculum
starting from fewer hops makes implicit multi-hop reasoning easier to learn,
and \citet{deng2024internalize} internalize CoT
by gradually removing CoT tokens during training.
We therefore train models to predict CoT steps at multiple horizons 
to learn more complex implicit reasoning.

\paragraph{Step dropout (SeDo).}
Our main approach, SeDo, implements multi-horizon prediction
by randomly removing reasoning steps from CoTs
and training models on both complete and partial CoTs.
Complete CoTs teach models to predict each step,
and partial CoTs teach them to also predict steps further ahead,
which requires performing the omitted steps implicitly.
Sampling different subsets of steps to omit allows SeDo to 
generate multiple training examples from a single CoT trace, 
and it requires no change to the architecture or the next-token objective.

To test whether multi-horizon prediction 
improves implicit reasoning beyond SeDo,
we also evaluate multi-token prediction (MTP;~\citealp{gloeckle2024multitoken})
and future-summary prediction (FSP;~\citealp{mahajan2026future}). 
Unlike SeDo, both approaches need to add extra prediction layers to the model.
In MTP, each extra layer predicts the token at one future position,
while FSP uses one extra layer to predict a bag-of-words summary of a future token window.

\newsavebox{\depoResultTable}
\begin{table}[t]
\centering
\sbox{\depoResultTable}{%
\fontsize{9}{10}\selectfont
\setlength{\tabcolsep}{4pt}
\renewcommand{\arraystretch}{1.18}
\begin{tabular}{@{}l@{\hspace{8pt}}ccc@{\hspace{8pt}}ccc@{}}
\toprule
& \multicolumn{3}{c}{Canon-Llama}
& \multicolumn{3}{c}{GPT2-RoPE} \\
\cmidrule(lr){2-4}\cmidrule(lr){5-7}
Method & K8 & K12 & K16 & K8 & K12 & K16 \\
\midrule
Answer-only & \textbf{100.00} & 98.83 & 62.50 & 0.00 & 0.78 & 0.78 \\
Full-fade   & 86.72 & 21.09 & 0.39 & 14.06 & 0.78 & 0.00 \\
\addlinespace[1pt]
MTP         & \textbf{100.00} & 99.22 & 94.92 & \textbf{95.31} & 50.00 & 10.55 \\
FSP         & \textbf{100.00} & 99.61 & 80.08 & 26.95 & 0.39 & 0.78 \\
iCoT-SI     & 98.44 & 99.22 & 84.77 & 75.00 & 3.91 & 0.39 \\
\midrule
SeDo        & \textbf{100.00} & \textbf{100.00} & \textbf{98.05}
            & \textbf{95.31} & \textbf{71.09} & \textbf{37.11} \\
\bottomrule
\end{tabular}}
\begin{minipage}[c]{0.27\linewidth}
\centering
\includegraphics[width=\linewidth,height=\dimexpr\ht\depoResultTable+\dp\depoResultTable\relax,keepaspectratio]{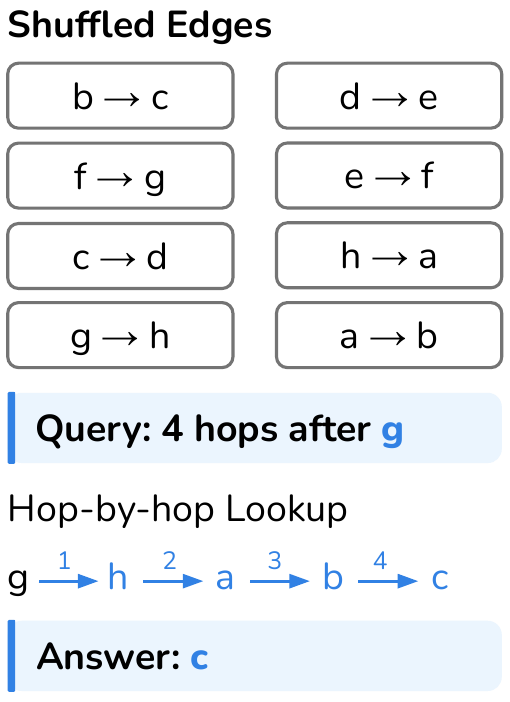}
\refstepcounter{figure}
\label{fig:depo-task}
\end{minipage}\hspace{0.035\linewidth}%
\begin{minipage}[c]{0.61\linewidth}
\centering
\usebox{\depoResultTable}%
\refstepcounter{table}%
\label{tab:depo}
\end{minipage}
\captionsetup{skip=3pt}
\caption*{
    \textbf{Figure~\ref{fig:depo-task} (left).} Illustration of the DEPO task.
    \textbf{Table~\ref{tab:depo} (right).} 
    Direct-answer accuracy (\%, KX means X-hop problems) on DEPO.
    Multi-horizon prediction methods (SeDo, MTP, and FSP) are helpful 
    for learning implicit reasoning, 
    as they all substantially outperform the answer-only baseline.
}
\end{table}

\paragraph{Experimental setup.}
To study implicit reasoning, we use DEPO, 
an in-context multi-hop reasoning task from \citet{allenzhu2025physics41}. 
We illustrate this task in Figure~\ref{fig:depo-task}. 
In DEPO, each instance provides a randomly generated directed cycle
with its edges presented in random order.
It then gives a starting node and a hop count $k$,
and asks the model to predict the node reached after $k$ hops.
Because each intermediate node determines which edge to follow next,
the model has to compute these intermediate nodes to produce the final answer,
whether or not it writes them out.
Therefore, if a model predicts the final node correctly
without writing out the intermediate nodes,
it has internalized these steps rather than skipped them.
Following \citet{allenzhu2025physics41},
we train an 8-layer Canon-Llama and a 12-layer GPT2-RoPE from scratch
for 150k updates on problems with up to 16 hops.
During training, the intermediate nodes serve as the CoT.
At test time, we evaluate whether models predict the final node directly,
without generating intermediate tokens.

We compare SeDo, MTP, and FSP with answer-only training
and two CoT-based baselines:
Full-fade, which mixes complete CoTs and answer-only examples,
and iCoT-SI~\citep{deng2024internalize},
which progressively removes CoT tokens.
MTP and FSP both use a four-token prediction window
and add three and one extra layers, respectively.
To match the answer-only test format,
all CoT-based methods except iCoT-SI
gradually replace CoT examples with answer-only examples
between 30k and 90k updates using a cosine schedule.
We include more details in Appendix~\ref{app:depo-setup}. 

\paragraph{Results.}
Table~\ref{tab:depo} shows that \emph{multi-horizon prediction is generally helpful}:
SeDo, MTP, and FSP all substantially improve
over answer-only training on both architectures.
In contrast, Full-fade, which also uses CoT supervision,
performs poorly at longer horizons.
This suggests that training models to predict across multiple steps
helps them perform these steps implicitly.
Among all methods, SeDo achieves the highest accuracy at every tested horizon: 
at 16 hops, it improves accuracy over answer-only training
from $62.50\%$ to $98.05\%$ on Canon-Llama
and from $0.78\%$ to $37.11\%$ on GPT2-RoPE.
It also outperforms iCoT-SI, which is specifically developed
to internalize CoT steps through a staged curriculum.
Moreover, SeDo learns longer horizons faster than iCoT-SI: 
on Canon-Llama, it stays above $80\%$ accuracy
at all horizons up to 16 hops after 75k updates,
compared with 145k updates for iCoT-SI (Figure~\ref{fig:depo-learning-progress}).

Beyond in-context reasoning, SeDo also helps models learn multi-hop reasoning
over parametric knowledge.
As we show in Appendix~\ref{app:implicit-learning},
on the 4-hop task of \citet{yao2025implicit},
SeDo needs only a quarter as many training questions as answer-only training.

\section{Generalization of explicit reasoning to harder problems}
\label{sec:complexity_generalization}

We next ask whether learning to reason more implicitly
helps explicit reasoning generalize.
Concretely, we train on simpler instances
and evaluate on instances requiring more reasoning steps,
\emph{while allowing models to generate a full CoT at test time}.
We focus on SeDo for three reasons.
First, it requires no architectural changes,
so it can be applied directly to pretrained models.
Second, it trains models to work with CoTs, including incomplete ones,
which are more likely on harder problems.
Third, it removes whole steps rather than individual tokens,
so models learn to predict future steps
rather than later tokens within the current step.

\begin{figure}[!t]
\centering
\includegraphics[width=0.85\linewidth]{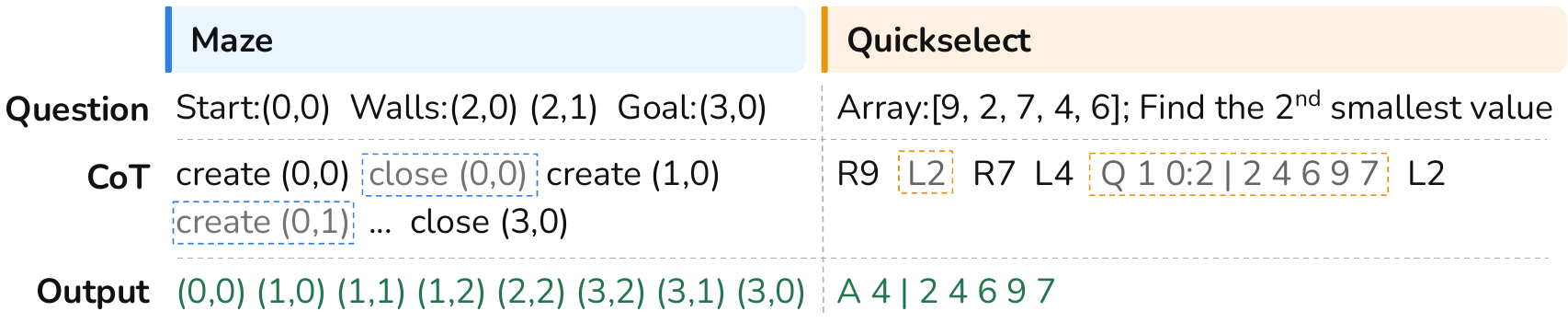}
\caption{
    Simplified examples of Maze and Quickselect traces.
    Dashed boxes mark steps that SeDo may omit.
    In Maze, \texttt{create} and \texttt{close} are A* search events.
    In Quickselect, Q records the current state,
    L/R record partition decisions, and A gives the answer.
}
\label{fig:maze-quickselect-examples}

\vspace{6pt}
\captionsetup{type=table}
\centering
\fontsize{9}{10}\selectfont
\setlength{\tabcolsep}{3pt}
\renewcommand{\arraystretch}{1.0}
\begin{tabular}{@{}l@{\hspace{10pt}}l@{\hspace{4pt}}l@{\hspace{12pt}}l@{\hspace{4pt}}l@{\hspace{17pt}}l@{\hspace{4pt}}l@{\hspace{12pt}}l@{\hspace{4pt}}l@{\hspace{17pt}}l@{\hspace{4pt}}l@{\hspace{12pt}}l@{\hspace{4pt}}l@{}}
\toprule
 & \multicolumn{4}{c}{Maze} & \multicolumn{4}{c}{Quickselect} & \multicolumn{4}{c}{GSM-$\infty$} \\
\cmidrule(lr){2-5}\cmidrule(lr){6-9}\cmidrule(l){10-13}
$H$ & \multicolumn{2}{@{}l}{$[200,500)$} & \multicolumn{2}{@{}l}{$[500,650)$} & \multicolumn{2}{@{}l}{$[140,300)$} & \multicolumn{2}{@{}l}{$[300,380)$} & \multicolumn{2}{@{}l}{$[26,41)$} & \multicolumn{2}{@{}l}{$[41,61)$} \\
\cmidrule(lr){2-3}\cmidrule(lr){4-5}\cmidrule(lr){6-7}\cmidrule(lr){8-9}\cmidrule(lr){10-11}\cmidrule(l){12-13}
Method & p@1 & p@16 & p@1 & p@16 & p@1 & p@16 & p@1 & p@16 & p@1 & p@16 & p@1 & p@16 \\
\midrule
Full & 82.6 & 90.4 & 24.7 & 43.7 & 59.4 & 72.9 & 30.5 & 50.9 & 92.4 & 96.0 & 43.9 & 59.6 \\
\midrule
Token Drop & 81.5 & 95.3 & 30.4 & 58.2 & 72.3 & 98.8 & 46.7 & 95.4 & \textbf{97.0} & \textbf{98.8} & 46.0 & 61.2 \\
MFT & 78.0 & 88.6 & 25.6 & 45.9 & 67.6 & 79.2 & 42.8 & 64.8 & 91.8 & 96.6 & 53.5 & 76.4 \\
\midrule
SeDo & \textbf{83.3} & \textbf{97.0} & \textbf{31.9} & \textbf{71.9} & \textbf{90.0} & \textbf{99.9} & \textbf{72.8} & \textbf{99.5} & \textbf{97.0} & 98.7 & \textbf{66.2} & \textbf{86.6} \\
\midrule \midrule
Full-fresh & \textit{84.2} & 92.4 & 27.0 & 48.8 & 64.3 & 77.5 & 35.6 & 57.7 & \textit{97.4} & \textit{99.2} & \textit{69.6} & \textit{89.3} \\
\bottomrule
\end{tabular}

\caption{
    Performance (\%) of Qwen3-1.7B on two OOD ranges per task. 
    p@1 is greedy accuracy, 
    and p@16 is success rate within 16 samples. 
    SeDo outperforms Full in every range under both metrics. 
    Among methods trained on the same problems, 
    it also achieves the highest p@16 on the harder range of every task. 
    Bold marks the best result among these methods. 
    Full-fresh uses five times as much training data, 
    and italics mark where it matches or exceeds the best of the others.
}
\label{tab:generalization-main}
\end{figure}

\subsection{Generalization across tasks}

\paragraph{Experimental setup.}
We evaluate on three tasks: two algorithmic tasks,
Maze~\citep{su2024dualformer} and Quickselect~\citep{velickovic2022clrs},
and a natural-language math reasoning task,
GSM-$\infty$~\citep{zhou2025gsminfinite}.
All three tasks have controllable complexity,
measured by a task-specific count $H$.
In Maze (Figure~\ref{fig:maze-quickselect-examples}, left),
given a maze, a start, and a goal, the model needs to generate
a solution path.
We use deterministic A* search events as the CoT,
where $H$ measures the number of search events (Appendix~\ref{app:generalization-setup}).
In Quickselect (Figure~\ref{fig:maze-quickselect-examples}, right),
given an array and a rank, the model needs to find the element at that rank.
We use the steps of the quickselect algorithm as the CoT,
recording each partition action and the updated array,
where $H$ is the number of pivot comparisons.
In GSM-$\infty$ (Figure~\ref{fig:gsm_probe_example}), 
the model is prompted to solve math word problems.
We use a CoT where each step computes one intermediate quantity,
with $H$ the number of mathematical operations.
We train on simpler problems
($100\leq H<200$ for Maze, $60\leq H<140$ for Quickselect,
and $16\leq H<26$ for GSM-$\infty$)
and test both within these ranges and on harder problems with larger $H$.

We post-train three base models on each task:
Qwen3-0.6B-Base, Qwen3-1.7B-Base~\citep{yang2025qwen3},
and Gemma3-1B-PT~\citep{gemmateam2025gemma3}.
We use base models so that they only learn to reason on these tasks from our training. 
For SeDo, we construct partial CoTs by omitting
each intermediate step independently with probability $0.3$, 
keeping questions and final answers unchanged. 
Each problem appears eight times, 
four with the complete CoT and four with partial CoTs.

We compare against four baselines.
The Full condition trains on eight complete CoTs per problem.
To compare SeDo against generic data augmentation,
we use two token-level baselines,
Token Drop and masked thought training (MFT;~\citealp{chen2024masked}).
They use the same mixture and omission probability as SeDo,
but select individual tokens instead of steps: 
Token Drop removes the selected tokens,
while MFT masks them in the input but still trains the model to predict them.
Finally, Full-fresh is a stronger baseline
that replaces the four partial CoTs with complete CoTs of four new problems,
and therefore uses five times as much individual problems 
with the same number of updates.
We train all methods for 80k updates
and tune the learning rate separately for each model, task, and method.
We report greedy accuracy (p@1) and success in 16 samples (p@16). 
More details are in Appendix~\ref{app:generalization-setup}.

\begin{table}[t]
\centering
\begin{minipage}[c]{.36\linewidth}
\includegraphics[width=\linewidth]{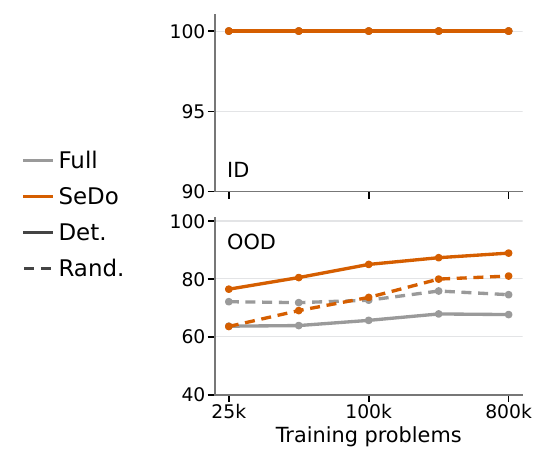}
\refstepcounter{figure}\label{fig:maze_data_scaling}
\end{minipage}\hfill
\begin{minipage}[c]{.55\linewidth}
\centering\small
\setlength{\tabcolsep}{2.3pt}
\renewcommand{\arraystretch}{1.13}
\begin{tabular}{@{}lllrrrr@{}}
\toprule
 & & & \multicolumn{2}{c}{p@1} & \multicolumn{2}{c}{p@16} \\
\cmidrule(lr){4-5}\cmidrule(l){6-7}
Task & Split & $H$ & Full & SeDo & Full & SeDo \\
\midrule
GSM-$\infty$ & ID & $[26,41)$ & 96.0 & \textbf{97.9} & 97.7 & \textbf{99.4} \\
 & OOD & $[41,61)$ & 70.8 & \textbf{85.0} & 80.0 & \textbf{94.5} \\
\midrule
Maze & ID & $[200,500)$ & \textbf{94.7} & 94.4 & 97.6 & \textbf{99.2} \\
 & OOD & $[500,800)$ & 42.6 & \textbf{43.3} & 57.9 & \textbf{76.9} \\
\midrule
Quickselect & ID & $[140,300)$ & 74.4 & \textbf{77.4} & 89.1 & \textbf{99.7} \\
 & OOD & $[300,380)$ & 42.6 & \textbf{50.8} & 70.8 & \textbf{98.4} \\
\bottomrule
\end{tabular}
\refstepcounter{table}\label{tab:continued-training}\label{tab:training-and-history}
\end{minipage}\par
\captionsetup{skip=3pt}
\caption*{
    \textbf{Figure~\ref{fig:maze_data_scaling} (left).}
    Maze scaling with deterministic (Det.) and randomized (Rand.) A* traces.
    We report validation p@32 on ID ($100\leq H<200$) and OOD ($200\leq H<650$) mazes.
    \textbf{Table~\ref{tab:continued-training} (right).}
    Self-generated CoT accuracy (\%) for Qwen3-0.6B after 20k updates from the same Full checkpoint.
    ID problems are in the same range as the self-generated solutions,
    which is the easier OOD range of the original training.
    See Appendix~\ref{app:continued-training-setup} for details.
}
\end{table}

\paragraph{Results.}
Table~\ref{tab:generalization-main} shows results for Qwen3-1.7B, 
where we observe that \emph{SeDo improves explicit reasoning on harder problems}
across all three tasks, under both greedy decoding and sampling.
For example, on Quickselect problems with $300\leq H<380$,
SeDo improves greedy accuracy from $30.5\%$ to $72.8\%$
and p@16 from $50.9\%$ to $99.5\%$.
On Maze problems with $500\leq H<650$, p@16 increases
from $43.7\%$ to $71.9\%$.
These gains also extend to natural-language reasoning:
on GSM-$\infty$ problems with $41\leq H<61$,
SeDo improves greedy accuracy from $43.9\%$ to $66.2\%$
and p@16 from $59.6\%$ to $86.6\%$.
Moreover, the gains grow with problem difficulty:
SeDo's p@16 gain over Full increases from 6.6, 27.0, and 2.7 points
on the easier OOD ranges of Maze, Quickselect, and GSM-$\infty$
to 28.2, 48.6, and 27.0 points on the harder ranges.
Appendix~\ref{app:generalization-results} reports results for all three models,
including ID performance, where we observe the same trends. 

\paragraph{SeDo vs.\ generic data augmentation.}
Is the improved generalization of SeDo 
simply due to generic effects of data augmentation,
such as noisier or more diverse training data?
Two comparisons with baselines suggest otherwise.
First, Token Drop and MFT perturb the same CoTs by the same amount at the token level.
If generic effects explained the gains, they would perform similarly.
Instead, \emph{omitting steps is more effective than omitting tokens}:
SeDo outperforms both baselines across models, tasks, and OOD ranges.
For example, on GSM-$\infty$ problems with $41\leq H<61$,
SeDo reaches $66.2\%$ greedy accuracy,
compared with $46.0\%$ for Token Drop and $53.5\%$ for MFT.

Second, if SeDo helped only by making the training data more diverse,
training on new problems would provide an upper bound.
We therefore compare SeDo with Full-fresh,
which uses five times as much training data.
\emph{SeDo is competitive with this upper bound}.
On Maze and Quickselect, SeDo outperforms Full-fresh,
with larger gaps on harder problems.
On GSM-$\infty$, SeDo outperforms Full-fresh on Gemma3-1B
and recovers most of its improvement over Full on the Qwen3 models,
These results suggest that SeDo helps by training implicit reasoning
rather than through generic augmentation effects.
In \S\ref{sec:understanding}, we further show that SeDo models
represent earlier intermediate results more accurately
and compute omitted ones implicitly to predict later steps.

\subsection{Generalization with non-unique reasoning steps}
\label{subsec:predictability_scaling}

Does SeDo's generalization improvement
require the next step to be uniquely determined?
When several next steps are possible, 
the CoT prefix may not specify which omitted steps were taken, 
making them harder to infer implicitly.
We therefore compare training on deterministic and randomized A* traces on the same mazes.
Specifically, randomized A* breaks ties at random and shuffles the order of neighbors,
so the same search history can have different valid continuations.
We use Qwen3-0.6B as the base model,
and scale training from 25k to 800k mazes
and increase the optimization budget proportionally, from 10k to 320k updates.
Figure~\ref{fig:maze_data_scaling} reports validation p@32.

\emph{SeDo improves generalization even with randomized traces,
but requires more data and training.}
Both methods reach near-perfect ID performance at all scales.
On OOD mazes, SeDo outperforms Full at every scale with deterministic traces.
Differently, with randomized traces, 
SeDo underperforms Full with limited data (at 25k and 50k mazes), 
catches up with more (at 100k), 
and finally outperforms Full with larger scales (at 400k and 800k).

\subsection{Generalization with self-generated CoTs}
\label{subsec:self-generated}

So far, we have trained on externally provided CoTs.
However, available training data may not come
with clearly separated steps that SeDo can omit.
One possible approach is to train on the available data first,
then have the model generate its own solutions 
in a format that a symbolic parser can split into reasoning steps, 
and apply SeDo to these solutions.
As a first step, we test whether SeDo improves generalization
using the Full model's own CoTs.
For each task, we use the Qwen3-0.6B Full checkpoint at 80k updates
to solve unseen problems from the easier OOD range,
and keep only verified solutions.
We then continue training this checkpoint on these solutions for 20k updates,
either with Full or with SeDo. 
For Maze, both models already perform well on the original harder OOD range
after continued training, so we extend the test range to $500\leq H<800$.

Table~\ref{tab:continued-training} shows that
\emph{SeDo also improves generalization when trained on the model's own solutions}.
On OOD problems, SeDo outperforms Full on all three tasks under both metrics.
For example, it improves greedy accuracy from $70.8\%$ to $85.0\%$ on GSM-$\infty$,
and p@16 from $70.8\%$ to $98.4\%$ on Quickselect and from $57.9\%$ to $76.9\%$ on Maze.
Appendix~\ref{app:continued-training-setup}
describes verification and reports scores on other splits.
SeDo's advantage also remains after GRPO training~\citep{shao2024deepseekmath}
on the easier OOD range (Appendix~\ref{app:rl}).

\FloatBarrier
\section{Understanding the benefits of implicit reasoning}\label{sec:understanding}

We now test whether SeDo indeed addresses
the two challenges of generalizing to harder problems that we have identified:
retrieving relevant results from the CoT,
and inferring needed results that are absent.
Specifically, we first inspect errors in GSM-$\infty$ solutions freely generated
by Full and SeDo models (\S\ref{subsec:free_errors}).
We then examine the two challenges more directly by giving models
complete (\S\ref{subsec:history_predictions})
and incomplete (\S\ref{subsec:probing}) CoT prefixes.
Finally, using looped language models,
we test whether more implicit computation also improves explicit reasoning
beyond SeDo (\S\ref{subsec:looped-transformers}).

\subsection{Errors in GSM-$\infty$ solutions}\label{subsec:free_errors}

To see where models fail to generalize, 
we examine greedy OOD solutions on GSM-$\infty$.
Because each CoT line computes one variable from earlier ones,
we can trace the first incorrect value in each solution back to its inputs:
we find that over $90\%$ of the errors made by Full models
are computation errors where the formula itself is correct
(Table~\ref{tab:free-errors}).
These errors indeed fall into two categories, 
corresponding to the two challenges we have identified:
(1) all inputs already appear correctly in the CoT,
but the model fails to retrieve and use them; and 
(2) an input was never computed,
and the model fails to compute it implicitly. 

\emph{SeDo reduces both types of errors for all three models}
(Table~\ref{tab:free-errors-main}; see Appendix~\ref{app:free-errors} for how we classify errors).
For example, on Qwen3-1.7B,
SeDo reduces errors with all inputs already in the CoT from 2,162 to 1,582,
and errors with an input that was never computed from 2,334 to 756, 
suggesting that SeDo addresses both challenges. 

\begin{table}[t]
\centering\small
\setlength{\tabcolsep}{3pt}
\renewcommand{\arraystretch}{1.12}
\begin{minipage}[t]{.55\linewidth}
\centering
\begin{tabular}[t]{@{}lrrrr@{}}
\toprule
& \multicolumn{2}{c}{Inputs correct} & \multicolumn{2}{c}{Skipped} \\
\cmidrule(lr){2-3}\cmidrule(l){4-5}
Model & Full & SeDo & Full & SeDo \\
\midrule
Qwen3-1.7B & 2,162 & 1,582 & 2,334 & 756 \\
Qwen3-0.6B & 2,541 & 1,829 & 2,306 & 1,124 \\
Gemma3-1B & 1,681 & 1,212 & 5,294 & 4,208 \\
\bottomrule
\end{tabular}
\refstepcounter{table}\label{tab:free-errors-main}
\end{minipage}\hfill
\begin{minipage}[t]{.38\linewidth}
\centering
\setlength{\tabcolsep}{4pt}
\begin{tabular}[t]{@{}lrr@{}}
\toprule
& \multicolumn{2}{c}{Complete prefix} \\
\cmidrule(l){2-3}
Task & Full & SeDo \\
\midrule
GSM-$\infty$ & 97.5 & 98.7 \\
Quickselect & 85.6 & 90.5 \\
Maze & 63.3 & 66.2 \\
\bottomrule
\end{tabular}
\refstepcounter{table}\label{tab:history_predictions}
\end{minipage}
\captionsetup{skip=3pt}
\caption*{
    \textbf{Table~\ref{tab:free-errors-main} (left).} Errors in greedy solutions to 14,000 OOD GSM-$\infty$ problems,
    classified by the first incorrect value: all inputs already appear correctly in the CoT,
    or an input was never computed. See Table~\ref{tab:free-errors} for all error types.
    \textbf{Table~\ref{tab:history_predictions} (right).} Accuracy (\%) of Qwen3-1.7B from complete prefixes.
    The prefix targets are the arithmetic result, the next partition state, and the full path, respectively.
}
\end{table}

\subsection{Predicting from complete CoT prefixes}\label{subsec:history_predictions}\label{subsec:gsm_probe}

\S\ref{subsec:free_errors} suggests that
SeDo retrieves and uses earlier results more accurately than Full on harder problems.
Here we further test this 
by giving both models the same complete and correct CoT prefixes: 
on GSM-$\infty$, the model computes the result of the next calculation; 
on Quickselect, it generates the next partition state; 
and on Maze, it generates the solution path after the complete search trace.

Consistent with \S\ref{subsec:free_errors}, 
SeDo is more accurate on all three tasks (Table~\ref{tab:history_predictions}).
It computes $98.7\%$ of GSM-$\infty$ results correctly, compared with $97.5\%$ for Full,
and also produces more correct Quickselect states ($90.5\%$ versus $85.6\%$)
and valid Maze paths ($66.2\%$ versus $63.3\%$).
Since all needed results are written in these prefixes,
these gains cannot come from handling skipped steps.

We next test whether SeDo models represent earlier intermediate results more accurately,
which makes these results easier to retrieve.
When the model writes an expression such as \texttt{total = parrots + owls},
it needs the values of \texttt{parrots} and \texttt{owls} from earlier lines.
We train linear probes on GSM-$\infty$ to decode each operand's value
from the value cache at the last token of its name,
which later positions read through attention.
We confirm that \emph{these values are indeed more decodable from SeDo models}:
for example, on Qwen3-1.7B, probes decode $97.0\%$ of operands for SeDo,
compared with $92.6\%$ for Full.
We also observe higher calculation accuracy when all operands are decoded correctly,
suggesting that the probe captures what the model uses.
We describe the details of the experimental setups in Appendix~\ref{app:complete_cot_prefix}, 
and list the full results in Table~\ref{tab:attention-v-probe}.

\subsection{Predicting from incomplete CoT prefixes}\label{subsec:probing}

This section further studies how SeDo models predict from incomplete CoT prefixes:
do they compute the absent results implicitly,
and use these results to predict later steps?
Since SeDo is trained on incomplete CoTs,
it might predict better from them simply because such CoTs are familiar to it,
not because it infers the missing results.
To rule this out, we take complete and correct OOD CoT prefixes
and make two deletions of the same size:
one removes steps that the next step needs,
and the other removes unrelated steps.
If SeDo is only more familiar with incomplete CoTs,
its advantage over Full should be similar after both deletions;
if it infers the deleted results from the earlier results they depend on,
its advantage should be much larger after deleting needed steps.
Specifically, on GSM-$\infty$, we delete the calculation of an operand of the next calculation,
or a nearby calculation that it does not depend on;
on Quickselect, we delete four comparisons from the current partition or from an earlier one;
and on Maze, we delete the search events of the previous and target cells,
or four events off the path.

\emph{SeDo's advantage is much larger when needed steps are deleted}
(Table~\ref{tab:history-deletion-main}).
Both models become less accurate, but SeDo's accuracy drops much less and remains high,
whereas Full largely fails on GSM-$\infty$ and Quickselect.
For example, when the calculation of an operand is deleted,
SeDo's GSM-$\infty$ accuracy drops from $98.6\%$ to $83.5\%$,
whereas Full's drops from $97.1\%$ to $11.0\%$.
Similarly, SeDo reaches $74.3\%$ versus $0.1\%$ on Quickselect and $97.2\%$ versus $64.1\%$ on Maze.
In contrast, when the same number of unrelated steps are deleted, the gaps are much smaller.
This suggests that SeDo's advantage does not come from being more familiar with incomplete CoTs,
but from inferring the deleted results from the earlier results they depend on.
Table~\ref{tab:targeted-history} lists the results for all three models,
including accuracy from the complete prefixes.

\paragraph{SeDo computes omitted results implicitly.}
To separate implicit reasoning from generalization,
we generate new GSM-$\infty$ problems within the training range,
and create two CoTs for each problem that differ only in
whether the calculation of an operand $V$ is present (Figure~\ref{fig:gsm_probe}).
We then train linear probes to decode $V$'s value
from the hidden state at the equals sign of the calculation that uses it:
for example, in \texttt{U = V * 2 =}, we probe at the second \texttt{=}.
When $V$'s calculation is present, probes decode $V$ accurately from both models
($95.6\%$ for Full and $96.2\%$ for SeDo).
However, \emph{when it is omitted, $V$ is much more decodable from SeDo models}
(Figure~\ref{fig:gsm_probe_curves}):
probes decode it in $60.0\%$ of cases for SeDo, compared with only $14.8\%$ for Full.

\paragraph{SeDo uses these results to predict later steps.}
In CoTs where $V$'s calculation is omitted,
we erase $V$'s value at the same position with LEACE~\citep{belrose2023leace},
which removes the directions that linearly encode $V$,
and measure how accurately SeDo predicts $U$.
\emph{Erasing $V$ reduces SeDo's accuracy on $U$ by 6.8 points,
whereas erasing the same number of random directions has no effect}.
More details and results for the other models are in Appendix~\ref{app:value-probing}.

\begin{table}[!t]
\centering\small
\setlength{\tabcolsep}{2pt}
\renewcommand{\arraystretch}{1.12}
\begin{minipage}[c]{.36\linewidth}
\centering
\begin{tabular}[t]{@{}lrrrr@{}}
\toprule
& \multicolumn{2}{c}{Unrelated} & \multicolumn{2}{c}{Needed} \\
\cmidrule(lr){2-3}\cmidrule(l){4-5}
Task & Full & SeDo & Full & SeDo \\
\midrule
GSM-$\infty$ & 97.7 & \textbf{98.9} & 11.0 & \textbf{83.5} \\
Quickselect & 67.5 & \textbf{90.3} & 0.1 & \textbf{74.3} \\
Maze & 97.7 & \textbf{98.0} & 64.1 & \textbf{97.2} \\
\bottomrule
\end{tabular}
\refstepcounter{table}\label{tab:history-deletion-main}
\end{minipage}\hfill
\begin{minipage}[c]{.27\linewidth}
\includegraphics[width=\linewidth]{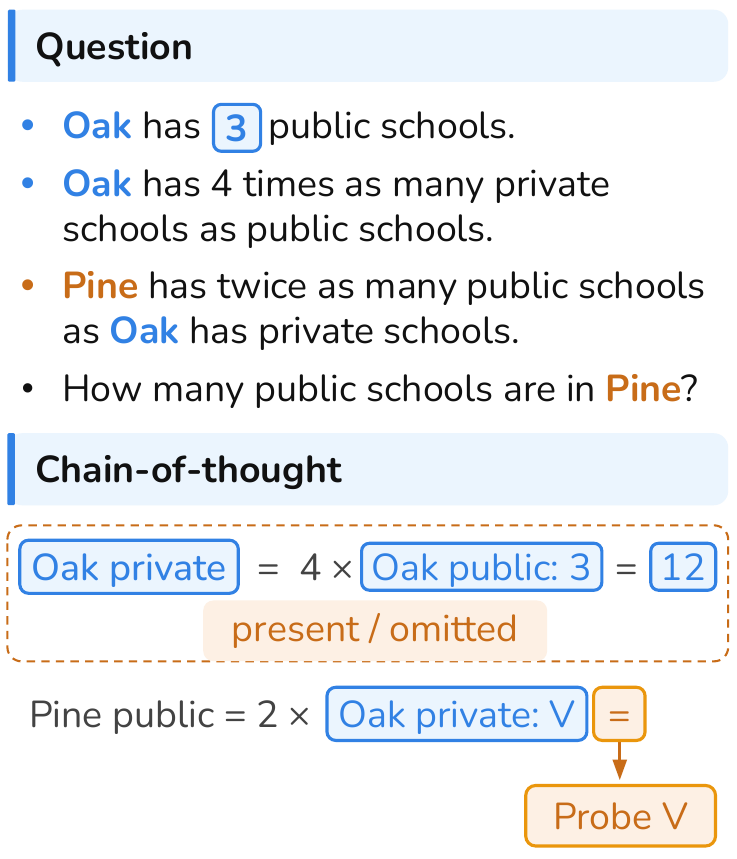}
\refstepcounter{figure}\label{fig:gsm_probing_analysis}\label{fig:gsm_probe_example}\label{fig:gsm_probe}
\end{minipage}\hfill
\begin{minipage}[c]{.31\linewidth}
\includegraphics[width=\linewidth]{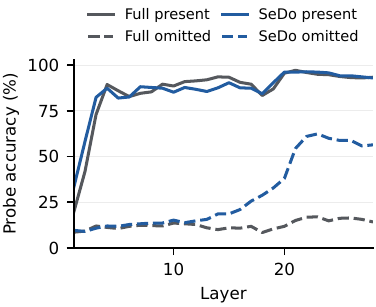}
\refstepcounter{figure}\label{fig:gsm_probe_curves}
\end{minipage}
\captionsetup{skip=3pt}
\caption*{
    \textbf{Table~\ref{tab:history-deletion-main} (left).} Accuracy (\%) of Qwen3-1.7B after deleting
    unrelated or needed steps of the same size. Maze scores the next coordinate.
    \textbf{Figure~\ref{fig:gsm_probe} (middle).} The probe predicts $V$ at the final equals sign.
    \textbf{Figure~\ref{fig:gsm_probe_curves} (right).} Qwen3-1.7B probing accuracy by layer,
    with $V$'s calculation present (solid) or omitted (dashed).
}
\end{table}

\subsection{More implicit computation helps explicit reasoning beyond SeDo}
\label{subsec:looped-transformers}

\begingroup
\setlength{\columnsep}{6pt}
\setlength{\intextsep}{3pt}
\setlength{\abovecaptionskip}{4pt}

We have shown that learning to reason more implicitly with SeDo
improves the generalization of explicit reasoning.
We now ask \emph{whether having more implicit computation 
generally helps explicit reasoning beyond SeDo}. 
For example, suppose a model can already compute \texttt{3 + 2 =} correctly.
Can it also compute \texttt{total = parrots + owls =} reliably within a CoT,
where it needs to retrieve \texttt{parrots = 3} and \texttt{owls = 2} from earlier steps?
If not, can improving its multi-step implicit reasoning
make this CoT step more accurate, as in SeDo?
We study these questions using pretrained looped language models,
where we can give the same model more implicit computation per token
by increasing the number of loops, without changing its parameters.

\begin{wrapfigure}{R}{.45\textwidth}
\centering
\includegraphics[width=\linewidth]{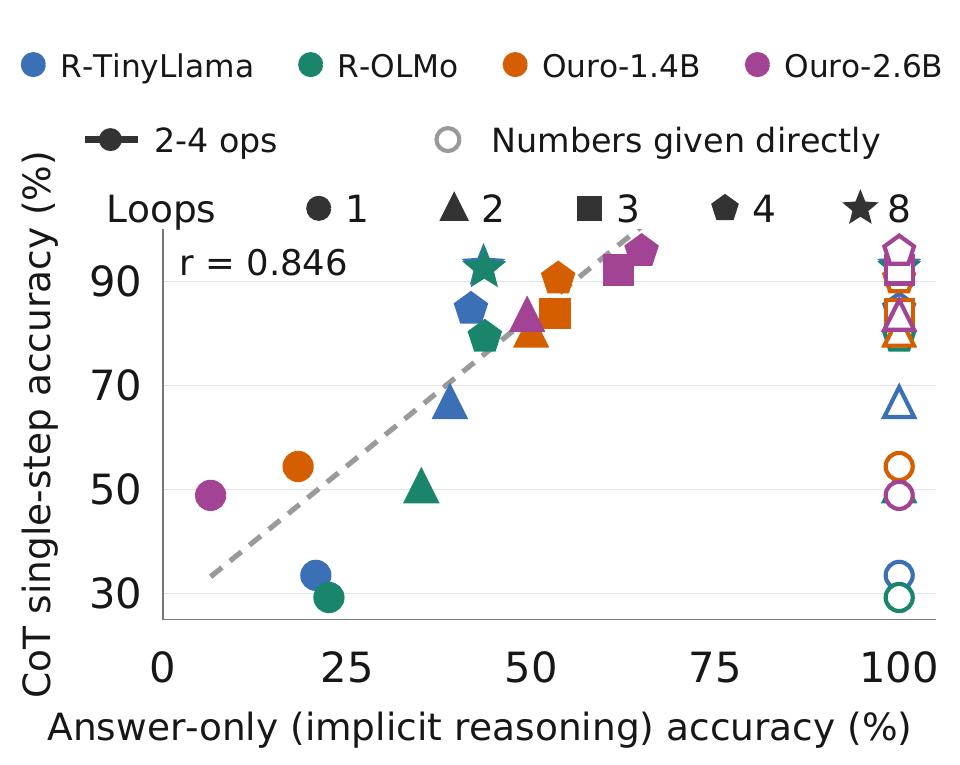}
\caption{More loops improve both answer-only arithmetic and CoT step accuracy. Hollow points show that the same single-step calculations are solved perfectly when the numbers are given directly.}
\label{fig:looping-cross-model}
\end{wrapfigure}

\paragraph{Experimental setup.}
We measure implicit reasoning with arithmetic expressions
that the model answers directly without CoT.
These include single-step expressions such as \texttt{3 + 2 =}
and multi-step expressions such as $((3+4)\times2)-5$,
which require two to four calculations.
We include only cases where all intermediate and final results are in 0--99.
We use 1-shot prompting for single-step expressions
and 3-shot prompting for multi-step ones. 

We measure single-step accuracy within a CoT
on GSM-$\infty$ problems with values in the same range.
Given the question and all correct preceding steps,
the model completes one calculation with 1-shot prompting,
such as \texttt{total = parrots + owls =},
which corresponds to the single-step expression \texttt{3 + 2 =} above.

We evaluate these tasks on four popular looped language models,
recurrent TinyLlama, recurrent OLMo \citep{mcleish2025teaching},
Ouro-1.4B, and Ouro-2.6B \citep{zhu2025scaling}, without further training.
We report \{1, 2, 4, 8\} loops for TinyLlama/OLMo and 1--4 loops for Ouro,
as further increasing loops yields little improvement%
~\citep{mcleish2025teaching,zhu2025scaling}.
We include further details in Appendix~\ref{app:looped-transformers}.

\paragraph{Results.}
\emph{More implicit computation improves explicit reasoning.}
Figure~\ref{fig:looping-cross-model} shows the results
across all models and loop counts.
Every model solves the single-step expressions perfectly at every loop count.
Surprisingly, however, with few loops,
it is much less accurate on the same calculations within a CoT.
As the number of loops increases,
both multi-step implicit reasoning and single-step accuracy within a CoT
improve substantially, and the two are highly correlated (Pearson's $r=0.846$).
Within each model family, the correlation is even higher
($r=0.952$ and $0.990$; see Appendix~\ref{app:looped-transformers}).

These results suggest that more implicit computation
improves explicit reasoning even in models not trained with SeDo.
This parallels the finding of \citet{sinha2026illusion}
that larger models execute far more steps correctly,
even when smaller models have near-perfect single-step accuracy,
and that of \citet{hosseini2024not} that smaller models show a larger gap
between solving two chained problems and solving each one alone.
Here, we increase computation through looping instead of model size.
\par\endgroup

\section{Discussion}

\paragraph{Implicit and explicit reasoning.}
Many previous studies use implicit reasoning as a replacement for CoT
to improve reasoning efficiency~\citep{deng2024internalize,hao2024coconut}.
However, removing CoT comes at a cost:
internalized CoT often underperforms explicit CoT~\citep{deng2024internalize},
and continuous latent reasoning can be unstable to train~\citep{wei2026simcot}.
We argue that implicit and explicit reasoning are better combined: 
discrete CoT makes multi-step reasoning easier to learn (\S\ref{sec:implicit_reasoning}),
and better implicit reasoning in turn improves generalization 
(\S\ref{sec:complexity_generalization}).
Because Transformers access earlier information through attention,
writing key intermediate results in the CoT makes them easy to reuse in later steps,
while other steps can be performed implicitly without being written out.

Recent works provide more implicit computation through architectural changes,
either by looping layers~\citep{mcleish2025teaching,zhu2025scaling,yao2026arloop,tml2026inkling}
or feeding the top-layer state back into the next token position%
~\citep{fan2020feedback,wang2026fullbandwidth,huang2026latentfeedback}.
These models also tend to produce shorter
but still legible and monitorable CoTs~\citep{tml2026inkling,wang2026monitorability}.
This is consistent with our results:
SeDo models still write out their reasoning,
and more loops make CoT steps more accurate (\S\ref{subsec:looped-transformers}).

\paragraph{Extending SeDo to broader tasks.}
Applying SeDo to broader tasks raises two questions.
First, which steps should be omitted?
We argue the key factor is how easily target steps can be predicted from context: 
for example, a model cannot recover information from a file it has not seen.
Our experiments (\S\ref{subsec:predictability_scaling}) also show that 
non-unique steps are also harder to predict and 
the benefit of performing implicit reasoning of those steps comes only after a larger scale. 
Therefore, instead of omitting steps uniformly at random,
future work could omit only steps that are more predictable,
and keep key steps such as insights or exploration.
Moreover, the omitted steps should also be small enough to learn:
our DEPO experiments (\S\ref{sec:implicit_reasoning}) show that learning many steps
without intermediate supervision is difficult.
But they should not be too small either,
as removing individual tokens is less effective than removing steps.
Second, how can we obtain enough training data with clear steps?
Models need many examples of similar steps to learn to perform them internally.
One option is to generate such data with models.
An LLM can rewrite free-form solutions into steps,
as in our exploratory study on MATH (Appendix~\ref{app:math}),
and a model trained on the available traces can generate more traces for SeDo,
as in our experiments with self-generated CoTs (\S\ref{subsec:self-generated}). 

\section{Conclusions}

We have shown that learning to reason more implicitly
improves explicit reasoning on harder problems.
Our method, SeDo, trains models on both complete CoTs
and partial CoTs with randomly omitted steps.
SeDo makes implicit reasoning easier to learn
and improves CoT reasoning on problems that require more steps.
We have also shown that more implicit computation improves
the accuracy of individual CoT steps even without SeDo training.
Learning from less data and extending SeDo to broader tasks
where steps are less clearly defined, 
and developing a better understanding of 
the balance between implicit and explicit reasoning, 
are promising future directions. 

\subsection*{AI use statement}
In this work, we used generative AI tools to help refine research hypotheses, 
provide feedback on experimental design, 
and assist with the implementation, 
including data generation pipeline and training pipeline. 
For the MATH experiment, we used Qwen3.6-27B to rewrite the training solutions into explicit steps.
We used generative AI tools to help write and check the proof in Appendix~\ref{app:retrieval-model}.
We did not use generative AI tools to formulate mathematical claims,
provide critical ingredients for mathematical proofs, or interpret experimental results.
Other required-disclosure tasks, including 
synthetic dataset generation, 
theoretical model or conceptual framework development, 
translation,
and qualitative or thematic data analysis, were not applicable to this work.

Additionally, we used generative AI tools to 
create or modify scientific figures, polish the writing, 
and suggest improvements to the structure of the paper. 
We reviewed all AI-assisted work. 
In particular, we manually reviewed AI-assisted code 
used in the core implementation and verified its correctness
through testing and empirical checks.

We take responsibility for the final content of this work, including text,
claims, and artifacts produced with the aid of generative AI.

\subsection*{Reproducibility statement}
We provide detailed information to facilitate reproduction of our results.
Appendix~\ref{app:sedo-method} explains SeDo with implementation details.
Appendices~\ref{app:depo-setup},
\ref{app:generalization-setup},
\ref{app:continued-training-setup}, and
\ref{app:rl} describe data generation,
training settings, and evaluation.
Appendices~\ref{app:analysis} and~\ref{app:looped-transformers} 
describe the details of 
the probing and pretrained looped language model experiments. 

\subsection*{Acknowledgements}
We gratefully
acknowledge the stimulating research environment of the
GRK 2853/1 “Neuroexplicit Models of Language, Vision,
and Action”, funded by the Deutsche Forschungsgemeinschaft under project number 471607914.

\bibliographystyle{iclr2027_conference}
\bibliography{iclr2027_conference}

\clearpage
\appendix
\raggedbottom

\section{SeDo}
\label{app:sedo-method}

\paragraph{Steps.}
We define a step as a unit of reasoning from the task's CoT: 
an intermediate node in DEPO, a search event in Maze,
a partition decision or state update in Quickselect,
or a line of calculation in GSM-$\infty$.
To build a partial CoT, we select each step independently with probability $p$,
\emph{without} selecting the question or the final answer.

\paragraph{SeDo.}
SeDo simply deletes the selected steps
and trains with standard next-token prediction on the shorter sequence.
SeDo mixes complete and partial CoTs.
On DEPO and the multi-hop knowledge task, $20\%$ of the examples are complete CoTs and $60\%$ are partial CoTs with $p=0.5$
(Appendices~\ref{app:depo-setup} and~\ref{app:knowledge}).
On Maze, Quickselect, GSM-$\infty$, and MATH, half of the copies of each problem are complete
and the other half are partial with $p=0.3$,
except in the Maze scaling experiment, where one of four copies is complete
(Appendix~\ref{app:generalization-setup}).

\paragraph{Example.}
Consider a CoT with three steps:
\begin{enumerate}
    \item \texttt{A = 3 + 2 = 5}, 
    \item \texttt{B = A * 2 = 10},
    \item \texttt{C = B - 1 = 9}. 
\end{enumerate}
If B is selected,
SeDo trains on the sequence of \texttt{A = 3 + 2 = 5} and \texttt{C = B - 1 = 9},
using an ordinary next-token prediction loss.
To predict \texttt{C}, the model therefore needs to infer \texttt{B = 10}
without seeing it.

\section{Why learning implicit reasoning encourages more accurate retrieval of earlier results}\label{app:retrieval-model}

We use a simple model to explain why learning implicit reasoning encourages the model
to retrieve earlier results more accurately.

\paragraph{Setup.}
We consider the simplest case of a CoT with two steps.
Given a value $A$ written in the context,
the first step computes $B = f(A)$, and the second computes $C = g(B)$,
as in the example $B = A \times 2$ and $C = B - 1$ in the introduction.
During training, $f$ and $g$ differ across CoTs.
A complete CoT trains two predictions: $B$ from $A$, and $C$ from the written $B$.
When $B$ is omitted, the model instead predicts $C$ from $A$ directly, i.e., it reasons implicitly.

In each prediction, the model retrieves a written value
from where it is written to the current position,
and computes the result from the retrieved value.
We write the retrieved representation of a written value $X$ as $h_X = \mu_X + e_X$,
where $\mu_X$ is the representation of $X$ without error and $e_X$ is a retrieval error,
whose size $\sigma_\theta = \|e_X\|_2$ depends on the parameters $\theta$ used for retrieval.
Moreover, computing each of $f$ and $g$ adds a computation error; 
we use $\tau_f$ and $\tau_g$ to denote the sizes of the computation errors
when a prediction computes only $f$ or only $g$ (e.g., calculating $B$ from $A$ or $C$ from $B$), 
and $\tau_{fg}$ the size when a prediction computes $f$ and then $g$ (e.g., calculating $C$ from $A$).
These sizes depend on a different set of parameters from $\theta$.

For a prediction, let $p$ be the probability of the correct token,
$z = \log \frac{p}{1 - p}$ its margin, which increases with $p$,
and $\ell(z) = -\log p = \log(1 + e^{-z})$ its loss, with $\ell'(z) = -(1 - p) = -\frac{1}{1 + e^{z}}$.

\paragraph{Assumptions.}
We make three assumptions.
\begin{enumerate}
\item \label{asm:computation}
\textbf{Each computation adds its own error.}
We assume computing both $f$ and $g$ consecutively produces 
a larger computation error than computing either alone,
i.e., $\tau_{fg} > \tau_f$ and $\tau_{fg} > \tau_g$.
\item \label{asm:margin}
\textbf{Larger errors lower the probability of the correct token.}
Let $\sigma_\theta$ and $\tau$ be the sizes of the retrieval and computation errors in a prediction.
We write the margin of any prediction as $m - \delta(\sigma_\theta, \tau)$,
where $m$ is the margin without errors and $\delta(\sigma_\theta, \tau)$ is how much the errors lower it, so $\delta(0, 0) = 0$.
We assume that a larger value of either error term 
produces a larger $\delta$, namely $\partial \delta / \partial \sigma_\theta > 0$ and $\partial \delta / \partial \tau > 0$,
and thus a lower margin and a lower probability of the correct token.
\item \label{asm:cross}
\textbf{More computation error does not make a retrieval error less harmful.}
Finally, we assume $\partial^2 \delta / \partial \sigma_\theta\, \partial \tau \ge 0$,
i.e., $\partial \delta / \partial \sigma_\theta$ does not decrease with $\tau$.
In other words, a larger error in computation 
does not cancel out the retrieval error.
\end{enumerate}

\paragraph{Gradient on the retrieval error.}
Consider a prediction with loss $L = \ell(z)$ and margin $z = m - \delta(\sigma_\theta, \tau)$.
By the chain rule,
\[
\frac{\partial L}{\partial \sigma_\theta}
= \ell'(z)\, \frac{\partial z}{\partial \sigma_\theta}
= -\frac{1}{1 + e^{z}} \cdot \Big[-\frac{\partial \delta(\sigma_\theta, \tau)}{\partial \sigma_\theta}\Big]
= \frac{\partial \delta(\sigma_\theta, \tau)}{\partial \sigma_\theta} \cdot \frac{1}{1 + e^{m - \delta(\sigma_\theta, \tau)}},
\]
which depends only on $\sigma_\theta$ and $\tau$. We denote it by $G(\sigma_\theta, \tau)$.
Training does not update $\sigma_\theta$ directly but $\theta$.
A gradient step with learning rate $\eta$ changes $\theta$ by
\[
\Delta\theta = -\eta\, \frac{\partial L}{\partial \theta} = -\eta\, G(\sigma_\theta, \tau)\, \frac{\partial \sigma_\theta}{\partial \theta},
\]
which, by the chain rule, changes $\sigma_\theta$ by
\[
\Delta\sigma_\theta \approx \frac{\partial \sigma_\theta}{\partial \theta} \cdot \Delta\theta
= -\eta\, G(\sigma_\theta, \tau)\, \Big\| \frac{\partial \sigma_\theta}{\partial \theta} \Big\|_2^2.
\]
Explicit and implicit reasoning retrieve from the same group of written values,
so $\sigma_\theta$ and $\|\partial \sigma_\theta / \partial \theta\|_2$ follow the same distribution in both, for any $f$ and $g$.
Therefore, taking the expectation, 
a larger gradient $G(\sigma_\theta, \tau)$ makes $\sigma_\theta$ decrease faster.

\paragraph{Omitting $B$ increases the gradient.}
Let $L_{A \to B}$, $L_{B \to C}$, and $L_{A \to C}$ be the losses of the three predictions we study,
which have the following margins:
\begin{center}
\begin{tabular}{@{}lll@{}}
\toprule
Prediction & Errors & Margin \\
\midrule
$B$ from $A$ & retrieving $A$, computing $f$ & $m - \delta(\sigma_\theta, \tau_f)$ \\
$C$ from the written $B$ & retrieving $B$, computing $g$ & $m - \delta(\sigma_\theta, \tau_g)$ \\
$C$ from $A$, with $B$ omitted & retrieving $A$, computing $f$ and $g$ & $m - \delta(\sigma_\theta, \tau_{fg})$ \\
\bottomrule
\end{tabular}
\end{center}
Their gradients are
\[
\frac{\partial L_{A \to B}}{\partial \sigma_\theta} = G(\sigma_\theta, \tau_f), \qquad
\frac{\partial L_{B \to C}}{\partial \sigma_\theta} = G(\sigma_\theta, \tau_g), \qquad
\frac{\partial L_{A \to C}}{\partial \sigma_\theta} = G(\sigma_\theta, \tau_{fg}).
\]
By Assumption~\ref{asm:computation}, $\tau_{fg} > \tau_f$ and $\tau_{fg} > \tau_g$.
Since $\partial^2 \delta / \partial \sigma_\theta\, \partial \tau \ge 0$ (Assumption~\ref{asm:cross}),
\[
\frac{\partial \delta(\sigma_\theta, \tau_{fg})}{\partial \sigma_\theta} \ge \frac{\partial \delta(\sigma_\theta, \tau_f)}{\partial \sigma_\theta},
\qquad
\frac{\partial \delta(\sigma_\theta, \tau_{fg})}{\partial \sigma_\theta} \ge \frac{\partial \delta(\sigma_\theta, \tau_g)}{\partial \sigma_\theta}.
\]
Since $\partial \delta / \partial \tau > 0$ (Assumption~\ref{asm:margin}),
\[
\delta(\sigma_\theta, \tau_{fg}) > \delta(\sigma_\theta, \tau_f),
\qquad
\delta(\sigma_\theta, \tau_{fg}) > \delta(\sigma_\theta, \tau_g),
\]
so
\[
\frac{1}{1 + e^{m - \delta(\sigma_\theta, \tau_{fg})}} > \frac{1}{1 + e^{m - \delta(\sigma_\theta, \tau_f)}},
\qquad
\frac{1}{1 + e^{m - \delta(\sigma_\theta, \tau_{fg})}} > \frac{1}{1 + e^{m - \delta(\sigma_\theta, \tau_g)}}.
\]
Therefore, for any $\sigma_\theta$, $f$, and $g$,
\[
G(\sigma_\theta, \tau_{fg}) > G(\sigma_\theta, \tau_f),
\qquad
G(\sigma_\theta, \tau_{fg}) > G(\sigma_\theta, \tau_g).
\]

Since the training loss averages over predicted positions,
a complete CoT gives the average gradient of its two predictions.
Taking the expectation over $\sigma_\theta$, $f$, and $g$ during training, a CoT with $B$ omitted thus gives a larger gradient:
\[
\mathbb{E}_{\sigma_\theta, f, g}\big[G(\sigma_\theta, \tau_{fg})\big]
> \frac{1}{2} \Big( \mathbb{E}_{\sigma_\theta, f, g}\big[G(\sigma_\theta, \tau_f)\big] + \mathbb{E}_{\sigma_\theta, f, g}\big[G(\sigma_\theta, \tau_g)\big] \Big).
\]
Since a larger gradient makes $\sigma_\theta$ decrease faster in expectation,
training on a mixture of complete CoTs and CoTs with $B$ omitted
decreases $\sigma_\theta$ faster than training on complete CoTs alone.
This encourages more accurate retrieval, including in complete CoTs.

\section{DEPO experimental details}
\label{app:depo-setup}

\paragraph{Data and evaluation.}
Following \citet{allenzhu2025physics41}, 
we generate training examples online with a maximum of 225 nodes,
hop counts up to 16, and ten queries per example.
Each node name contains one or two tokens drawn from a vocabulary of 50 symbols.
We use a CoT that lists intermediate nodes before the final answer.
Table~\ref{tab:depo} reports results from the final 150,000-update checkpoint.

\paragraph{Models and optimization.}
Canon-Llama has eight layers, a hidden size of 512, eight attention heads,
and the ABCD Canon configuration.
GPT2-RoPE has twelve layers, a hidden size of 768, twelve attention heads,
and an intermediate size of 3,072. 
It uses rotary position embeddings, RMSNorm, 
and an ungated SiLU feed-forward network. 

Both architectures are initialized from scratch.
We use 2,048-token training blocks and a global batch of 128 blocks.
Training uses AdamW with weight decay $0.03$,
$\beta_1=0.9$, $\beta_2=0.98$, $\epsilon=10^{-6}$,
gradient clipping at $1.0$, and bfloat16 precision.
Except for iCoT-SI, which specifies a curriculum, 
we warm up for 1,000 updates and then use cosine
learning-rate decay to $0.1$ times the peak rate.
We search learning rates over
$\{3\times10^{-4}, 5\times10^{-4}, 1\times10^{-3}, 2\times10^{-3}\}$
and select the rate for each method and architecture by validation accuracy.

\paragraph{Answer-only schedule.}
Answer-only training uses no intermediate nodes.
All other methods except iCoT-SI start from a mixture of
answer-only examples and CoTs,
then gradually replace the CoTs with answer-only examples
using a cosine schedule from update 30,000 to 90,000.
After update 90,000, all examples are answer-only.

\paragraph{CoT mixtures.}
Full-fade starts with $20\%$ answer-only examples and $80\%$ complete CoTs.
SeDo starts with $20\%$ answer-only examples, $20\%$ complete CoTs,
and $60\%$ partial CoTs,
in which each intermediate node is omitted independently with probability $0.5$.

\paragraph{Multi-token objectives.}
MTP and FSP use the same mixture as Full-fade.
MTP predicts each of the next four tokens with a separate one-layer head.
FSP adds one one-layer head that predicts which tokens
appear in the next four positions,
trained with binary cross-entropy and a loss weight of $1$.
In total, MTP adds three extra layers and FSP adds one,
while next-token prediction still uses eight layers for Canon-Llama
and twelve for GPT2-RoPE.

\paragraph{iCoT-SI.}
iCoT-SI instead removes tokens from the beginning of the CoT over training.
We search over removing one token every \{1000, 2000, 3000, 4000\} updates. 
We set its removal smoothing parameter to $4$, keep the learning rate constant,
and reset the optimizer state whenever the number of removed tokens increases.

\FloatBarrier
\Needspace{18\baselineskip}
\section{Learning implicit reasoning}
\label{app:implicit-learning}

\Needspace{14\baselineskip}
\subsection{DEPO learning progress}
\begin{figure}[H]
\centering
\includegraphics[width=.47\linewidth]{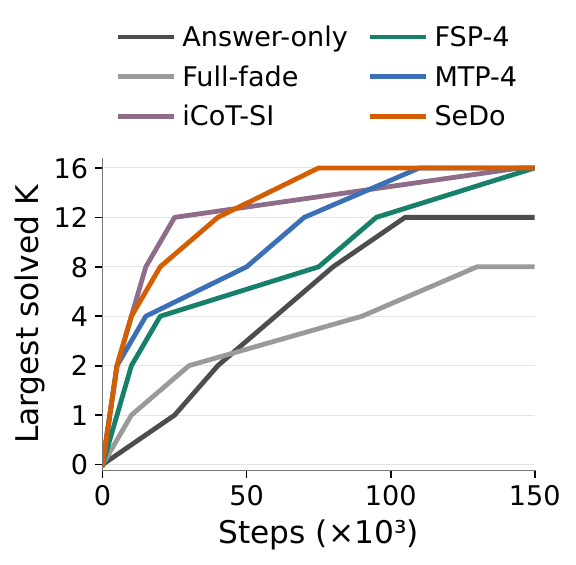}
\caption{DEPO learning progress. 
The y axis shows the largest tested hop count solved 
(i.e., accuracy reaches $80\%$ and stays above it afterwards). 
FSP and MTP add one and three extra layers, respectively.}
\label{fig:depo-learning-progress}
\end{figure}

Figure~\ref{fig:depo-learning-progress} shows how many hops Canon-Llama learns
to reason over during training on DEPO.
SeDo reaches $80\%$ accuracy across the tested hop counts up to 16
after 75k updates, compared with 110k for MTP, 145k for iCoT-SI, and 150k for FSP.

\subsection{Implicit lookahead}
We also test whether multi-horizon prediction helps models learn to look ahead implicitly,
using the graph task from \citet{ye2025beyond}.
Each problem gives the shuffled edges of two six-node directed paths that
intersect at one node, together with a start and a goal.
The model must choose the path that reaches the goal and output its edges in order.
Planning Distance (PD) is the distance from the choice to the goal.
At $\mathrm{PD}=5$, choosing the first edge requires looking five edges ahead.
We train a six-layer GPT-2-style model from scratch with depth-first-search
traces and evaluate exact-match accuracy without generating a CoT.

\begin{figure}[H]
\centering
\begin{subfigure}[c]{.40\linewidth}
\centering
\includegraphics[width=\linewidth]{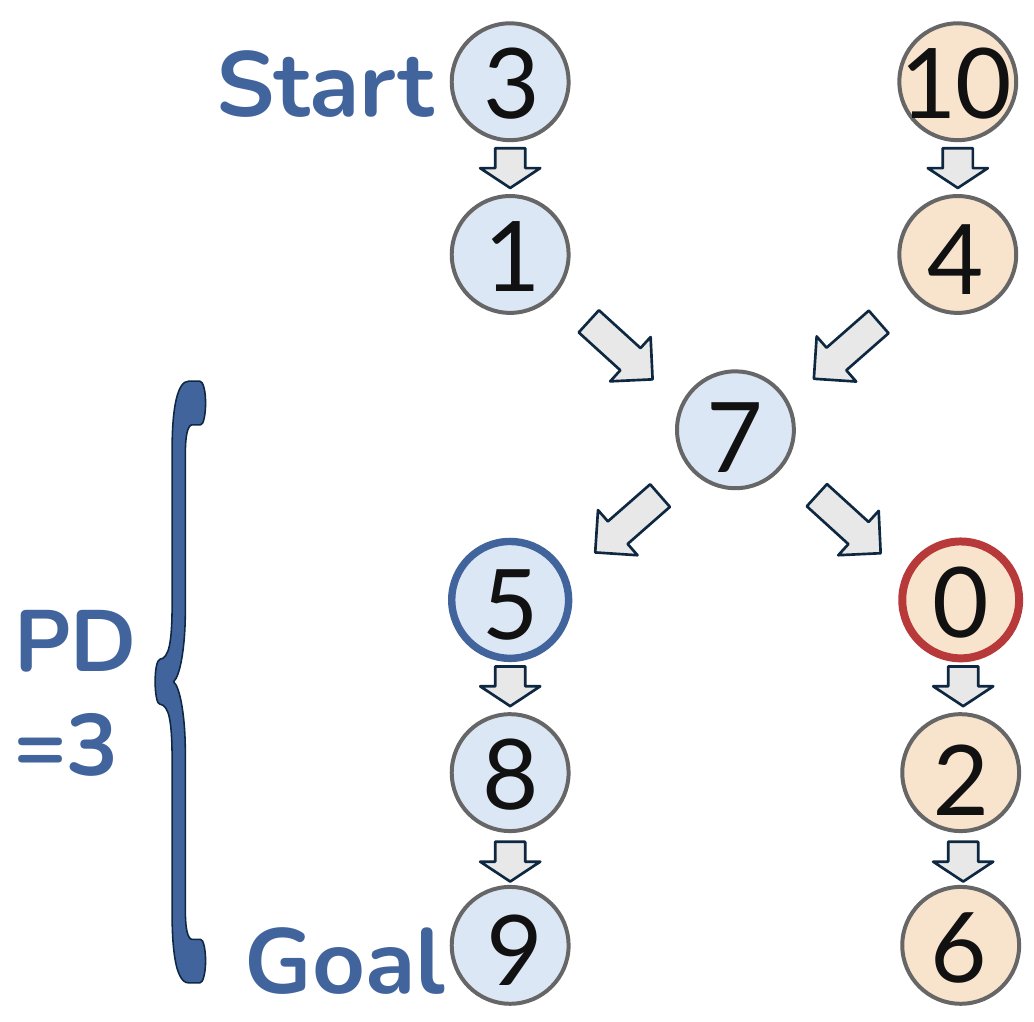}
\caption{Lookahead task.}
\end{subfigure}\hspace{.03\linewidth}
\begin{subfigure}[c]{.48\linewidth}
\centering
\includegraphics[width=\linewidth]{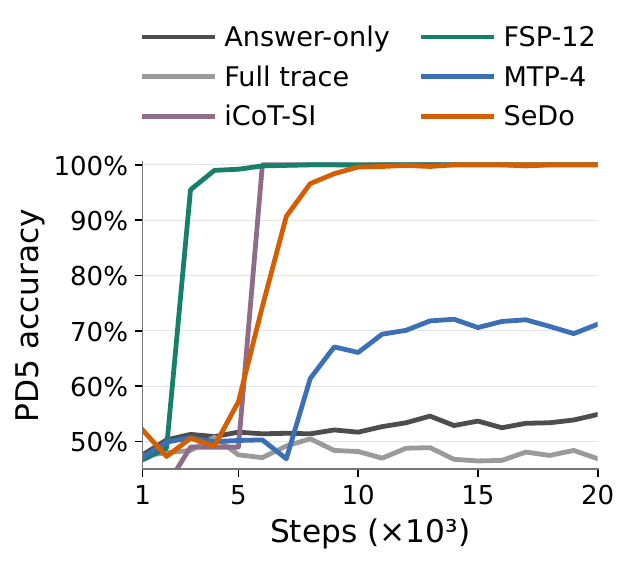}
\caption{Learning implicit lookahead.}
\end{subfigure}
\caption{Implicit lookahead. Left: an instance with $\mathrm{PD}=3$;
blue marks the solution path and orange the distractor.
Right: direct-answer validation accuracy at $\mathrm{PD}=5$.
Random guessing achieves $50\%$.}
\label{fig:mp-appendix}
\end{figure}

Answer-only and Full training remain near $50\%$.
MTP with a four-token window (MTP-4) reaches $71.2\%$ at 20k updates,
while SeDo, FSP with a 12-token window (FSP-12), and iCoT-SI reach $100\%$.
These results show that multi-horizon prediction also helps models learn to look ahead implicitly,
which may benefit planning.

\Needspace{14\baselineskip}
\subsection{Multi-hop knowledge reasoning}
\label{app:knowledge}
Our experiments on DEPO (\S\ref{sec:implicit_reasoning})
show that SeDo substantially improves the efficiency of
learning implicit reasoning over facts given in the context.
Here, we further test whether
SeDo similarly helps implicit reasoning over facts stored in model parameters.
Similar to DEPO,
learning multi-step implicit reasoning is known to be data-hungry:
\citet{yao2025implicit} show that the training data required
for $k$-hop reasoning without CoT grows exponentially with $k$.
We therefore test whether SeDo reduces this requirement.

Specifically, we use their 4-hop task.
Following their setup, we train GPT-2 models from scratch on entity profiles
(e.g., ``Jennifer's instructor is Mary'')
and questions (e.g., ``Who is Jennifer's instructor?''),
and evaluate them on held-out 4-hop questions without intermediate tokens.
We vary the number of training questions from 4k to 80k.
For SeDo, the CoT lists the intermediate entities.
As on DEPO, SeDo starts with $20\%$ answer-only examples, $20\%$ complete CoTs,
and $60\%$ partial CoTs, in which each intermediate entity is omitted independently with probability $0.5$.
As in DEPO, we also gradually replace CoT examples with answer-only examples,
here between 4k and 12k updates.
We use a training budget of 20k updates with learning rate $5 \times 10^{-4}$,
and compare with the answer-only results reported by \citet{yao2025implicit}.

\begin{figure}[H]
\centering
\includegraphics[width=.93\linewidth]{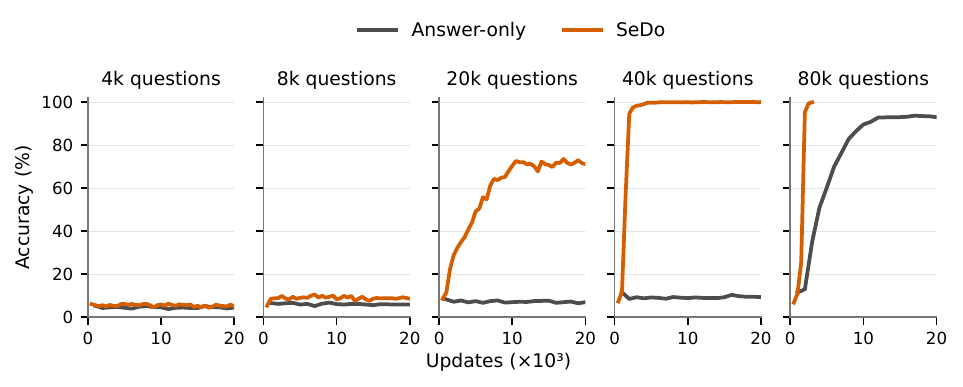}
\caption{Accuracy on held-out 4-hop questions during training,
for different numbers of training questions.}
\label{fig:knowledge}
\end{figure}

\emph{SeDo learns 4-hop reasoning with a quarter of the training questions.}
As Figure~\ref{fig:knowledge} shows,
answer-only training needs 80k training questions to learn the task,
reaching $93.0\%$ accuracy after 20k updates.
In contrast, with 20k questions, SeDo already reaches $71.2\%$,
whereas answer-only training reaches only $7.0\%$.
With 40k questions, SeDo reaches $100\%$, compared with $9.4\%$.
With 80k questions, SeDo also learns much faster,
reaching $99.9\%$ after 3k updates. 

\section{Details of the generalization experiments}
\label{app:generalization-setup}

\paragraph{Data.}
\emph{Maze.} The base training pool contains 116,780 $25\times25$ mazes with $100\leq H<200$.
CoTs come from deterministic A* search:
each records the search events and ends with the solution path.
To measure maze difficulty independently of this particular trace,
$H$ is the median number of search events across eight randomized A* runs.
\emph{Quickselect.} The base training pool contains 159,266 problems with $60\leq H<140$.
CoTs come from stable Quickselect,
using the last element of the active array as the pivot.
For each partition, the CoT records whether each other element goes left or right,
and then the updated array and active range.
The final line gives the selected value and the terminal array.
\emph{GSM-$\infty$.} The base training pool contains 404,970 problems with $16\leq H<26$,
generated with the official forward generator and its three templates
(Crazy Zootopia, Teachers in School, and Movie Festival Awards),
with irrelevant statements removed.
CoTs follow the computational graph in topological order,
with each line giving a variable name, its expression, and its value.
The final line gives the answer after an \texttt{[ANSWER]} marker.

Each base problem has eight training copies.
Full uses eight complete copies.
SeDo, Token Drop and MFT retain four complete copies and perturb the other four
as described in \S\ref{sec:complexity_generalization}. Full-fresh uses four complete
base copies and four distinct fresh questions per base problem, giving it access to five
times as many distinct questions.

\paragraph{Optimization.}
We train with AdamW in bfloat16 precision and compute loss only on completion tokens.
We pack examples into sequences using the training settings in
Table~\ref{tab:generalization-training-settings}.
We use zero weight decay and clip gradients at 1.
The learning rate increases linearly during warmup, then follows cosine decay
to $10\%$ of its peak.
We choose the peak learning rate from
$\{5\times10^{-6},1\times10^{-5},3\times10^{-5},5\times10^{-5}\}$
using greedy accuracy on OOD validation problems at 80k updates for each task, model, and method.
Table~\ref{tab:generalization-learning-rates} lists the chosen rates.

\begin{table}[H]
\centering
\small
\begin{tabular}{lrrrr}
\toprule
Task & Updates & Global batch & Pack length & Warmup \\
\midrule
Maze & 80,000 & 4 & 8,192 & 1,000 \\
Quickselect & 80,000 & 4 & 8,192 & 1,000 \\
GSM-$\infty$ & 80,000 & 16 & 2,048 & 1,000 \\
\bottomrule
\end{tabular}
\caption{Training settings. Global batch size counts packed sequences per update.}
\label{tab:generalization-training-settings}
\end{table}

\begin{table}[H]
\centering
\small
\begin{tabular}{llccccc}
\toprule
Model & Task & Full & Token Drop & MFT & SeDo & Full-fresh \\
\midrule
Qwen3-0.6B & Maze & $5\times10^{-6}$ & $5\times10^{-6}$ & $5\times10^{-6}$ & $5\times10^{-6}$ & $5\times10^{-6}$ \\
 & Quickselect & $5\times10^{-6}$ & $1\times10^{-5}$ & $5\times10^{-6}$ & $1\times10^{-5}$ & $5\times10^{-6}$ \\
 & GSM-$\infty$ & $5\times10^{-6}$ & $1\times10^{-5}$ & $5\times10^{-6}$ & $3\times10^{-5}$ & $1\times10^{-5}$ \\
\midrule
Qwen3-1.7B & Maze & $5\times10^{-6}$ & $5\times10^{-6}$ & $1\times10^{-5}$ & $5\times10^{-6}$ & $5\times10^{-6}$ \\
 & Quickselect & $5\times10^{-6}$ & $1\times10^{-5}$ & $5\times10^{-6}$ & $1\times10^{-5}$ & $5\times10^{-6}$ \\
 & GSM-$\infty$ & $1\times10^{-5}$ & $3\times10^{-5}$ & $5\times10^{-6}$ & $1\times10^{-5}$ & $5\times10^{-6}$ \\
\midrule
Gemma3-1B & Maze & $5\times10^{-6}$ & $3\times10^{-5}$ & $5\times10^{-6}$ & $1\times10^{-5}$ & $5\times10^{-6}$ \\
 & Quickselect & $3\times10^{-5}$ & $1\times10^{-5}$ & $5\times10^{-6}$ & $5\times10^{-6}$ & $3\times10^{-5}$ \\
 & GSM-$\infty$ & $1\times10^{-5}$ & $1\times10^{-5}$ & $3\times10^{-5}$ & $3\times10^{-5}$ & $1\times10^{-5}$ \\
\bottomrule
\end{tabular}
\caption{Selected peak learning rates.}
\label{tab:generalization-learning-rates}
\end{table}

\paragraph{Evaluation.}
We evaluate on held-out test problems with greedy decoding (p@1) and sampling.
For sampling, we use temperature $1$ and top-$p=1$ on Maze and Quickselect,
and temperature $0.6$, top-$p=0.95$, and top-$k=20$ on GSM-$\infty$.
We evaluate path validity in Maze and final-answer correctness
in Quickselect and GSM-$\infty$.
We report p@$k$, the estimated probability that at least one of $k$ sampled
solutions is correct, averaged over test problems.
The ID, easier OOD, and harder OOD test sets contain 1,000, 3,000, and 1,500 Maze questions,
respectively. The corresponding counts are 1,000, 2,000, and 1,000 for Quickselect,
and 4,000, 6,000, and 8,000 for GSM-$\infty$.

\paragraph{Supervised tokens.}
Table~\ref{tab:supervised-tokens} reports the number of supervised target tokens for each method.
Qwen3 denotes both Qwen3-0.6B and Qwen3-1.7B, which share the tokenizer and training data.

\begin{table}[H]
\centering
\begin{tabular}{llrrrrr}
\toprule
Model & Task & Full & Token Drop & MFT & SeDo & Full-fresh \\
\midrule
Qwen3 & Maze & 1,024 & 979 & 1,024 & 979 & 1,024 \\
 & Quickselect & 1,831 & 1,808 & 1,831 & 1,807 & 1,831 \\
 & GSM-$\infty$ & 770 & 730 & 770 & 729 & 769 \\
\midrule
Gemma3 & Maze & 1,008 & 1,010 & 1,008 & 1,010 & 1,007 \\
 & Quickselect & 1,827 & 1,803 & 1,827 & 1,801 & 1,826 \\
 & GSM-$\infty$ & 758 & 720 & 758 & 718 & 758 \\
\bottomrule
\end{tabular}
\caption{Supervised target tokens during training (millions).}
\label{tab:supervised-tokens}
\end{table}

\paragraph{Maze scaling with randomized A*.}
For \S\ref{subsec:predictability_scaling}, we train Qwen3-0.6B with Full and SeDo
on 25k, 50k, 100k, 400k, and 800k mazes with $100\leq H<200$,
using CoTs from either deterministic or randomized A* on the same mazes.
Randomized A* breaks ties at random and shuffles the order of neighbors,
and we generate one randomized trace per maze.
Each maze has four training copies:
Full uses four complete copies,
whereas SeDo uses one complete copy and three partial copies.
In each partial copy, we keep the first and last search events,
omit each other event independently with probability $0.3$,
and resample if no event is omitted.

We scale the number of updates with the number of mazes,
using 10k, 20k, 40k, 160k, and 320k updates, respectively,
with the Maze batch and pack sizes in Table~\ref{tab:generalization-training-settings}.
The learning rate warms up linearly to $5\times10^{-5}$ over 1,000 updates and then stays constant.
To evaluate each scale, we branch off this run
and decay the learning rate linearly to $10\%$ of the peak
over the last 1k, 2k, 4k, 10k, and 10k updates, respectively.
We report p@32 on 235 ID ($100\leq H<200$) and 947 OOD ($200\leq H<650$) validation mazes,
sampling 32 solutions per maze with temperature $1$ and top-$p=1$.

\FloatBarrier
\Needspace{14\baselineskip}
\section{Generalization results across models}
\label{app:generalization-results}

Tables~\ref{tab:maze-generalization-all}--\ref{tab:gsm-generalization-all}
report results for all three models. For each task, the first complexity range
is in-distribution and the remaining two are out-of-distribution.

\begin{table}[ht]
\centering
\fontsize{9}{11}\selectfont
\setlength{\tabcolsep}{3pt}
\renewcommand{\arraystretch}{1.08}
\begin{tabular}{@{}l@{\hspace{10pt}}lll@{\hspace{14pt}}lll@{\hspace{14pt}}lll@{}}
\toprule
\multicolumn{10}{c}{Maze} \\
$H$ & \multicolumn{3}{@{}l}{$100\leq H<200$} & \multicolumn{3}{@{}l}{$200\leq H<500$} & \multicolumn{3}{@{}l}{$500\leq H<650$} \\
\cmidrule(lr){2-4}\cmidrule(lr){5-7}\cmidrule(l){8-10}
Method & p@1 & p@8 & p@16 & p@1 & p@8 & p@16 & p@1 & p@8 & p@16 \\
\midrule
\multicolumn{10}{@{}l}{\textbf{Qwen3-1.7B}} \\
Full & 100.0 & 100.0 & 100.0 & 82.6 & 88.3 & 90.4 & 24.7 & 39.4 & 43.7 \\
\cmidrule(lr){1-10}
Token Drop & 100.0 & 100.0 & 100.0 & 81.5 & 92.9 & 95.3 & 30.4 & 50.0 & 58.2 \\
MFT & 99.8 & 100.0 & 100.0 & 78.0 & 86.4 & 88.6 & 25.6 & 41.8 & 45.9 \\
\cmidrule(lr){1-10}
SeDo & 100.0 & 100.0 & 100.0 & \textbf{83.3} & \textbf{94.5} & \textbf{97.0} & \textbf{31.9} & \textbf{60.8} & \textbf{71.9} \\
Full-fresh & 100.0 & 100.0 & 100.0 & \textit{84.2} & 91.2 & 92.4 & 27.0 & 43.9 & 48.8 \\
\midrule
\multicolumn{10}{@{}l}{\textbf{Qwen3-0.6B}} \\
Full & 99.8 & 99.9 & 100.0 & 74.9 & 83.9 & 85.9 & 13.5 & 24.5 & 27.6 \\
\cmidrule(lr){1-10}
Token Drop & 99.9 & 100.0 & 100.0 & 75.9 & 90.1 & 94.0 & 21.3 & 42.9 & 53.1 \\
MFT & 99.7 & 99.9 & 100.0 & 72.1 & 83.5 & 86.0 & 14.0 & 25.4 & 30.2 \\
\cmidrule(lr){1-10}
SeDo & 100.0 & 100.0 & 100.0 & \textbf{76.3} & \textbf{92.1} & \textbf{96.0} & \textbf{22.6} & \textbf{53.0} & \textbf{65.2} \\
Full-fresh & 99.9 & 99.9 & 100.0 & \textit{80.8} & 89.7 & 91.9 & \textit{25.1} & 40.0 & 45.1 \\
\midrule
\multicolumn{10}{@{}l}{\textbf{Gemma3-1B}} \\
Full & 99.3 & 99.6 & 99.7 & 65.9 & 74.8 & 77.4 & 16.9 & 28.0 & 31.9 \\
\cmidrule(lr){1-10}
Token Drop & 99.0 & 100.0 & 100.0 & \textbf{71.2} & \textbf{89.4} & 92.8 & 20.5 & 44.8 & 53.2 \\
MFT & 98.3 & 99.8 & 99.8 & 64.4 & 79.7 & 83.4 & 16.3 & 33.7 & 39.8 \\
\cmidrule(lr){1-10}
SeDo & 99.8 & 100.0 & 100.0 & 69.9 & \textbf{89.4} & \textbf{93.3} & \textbf{21.0} & \textbf{50.0} & \textbf{59.9} \\
Full-fresh & 99.6 & 99.7 & 99.8 & 68.3 & 79.3 & 82.1 & 14.3 & 27.7 & 32.2 \\
\bottomrule
\end{tabular}
\caption{Maze test performance (\%). Full-fresh trains on five times as many distinct questions. Bold marks the best OOD result among the other methods, and italics mark Full-fresh results that match or exceed it.}
\label{tab:maze-generalization-all}
\end{table}
\clearpage
\begin{table}[ht]
\centering
\fontsize{9}{11}\selectfont
\setlength{\tabcolsep}{3pt}
\renewcommand{\arraystretch}{1.08}
\begin{tabular}{@{}l@{\hspace{10pt}}lll@{\hspace{14pt}}lll@{\hspace{14pt}}lll@{}}
\toprule
\multicolumn{10}{c}{Quickselect} \\
$H$ & \multicolumn{3}{@{}l}{$60\leq H<140$} & \multicolumn{3}{@{}l}{$140\leq H<300$} & \multicolumn{3}{@{}l}{$300\leq H<380$} \\
\cmidrule(lr){2-4}\cmidrule(lr){5-7}\cmidrule(l){8-10}
Method & p@1 & p@8 & p@16 & p@1 & p@8 & p@16 & p@1 & p@8 & p@16 \\
\midrule
\multicolumn{10}{@{}l}{\textbf{Qwen3-1.7B}} \\
Full & 100.0 & 100.0 & 100.0 & 59.4 & 70.1 & 72.9 & 30.5 & 45.3 & 50.9 \\
\cmidrule(lr){1-10}
Token Drop & 99.9 & 100.0 & 100.0 & 72.3 & 98.2 & 98.8 & 46.7 & 92.3 & 95.4 \\
MFT & 100.0 & 100.0 & 100.0 & 67.6 & 77.1 & 79.2 & 42.8 & 60.2 & 64.8 \\
\cmidrule(lr){1-10}
SeDo & 100.0 & 100.0 & 100.0 & \textbf{90.0} & \textbf{99.6} & \textbf{99.9} & \textbf{72.8} & \textbf{98.6} & \textbf{99.5} \\
Full-fresh & 99.9 & 100.0 & 100.0 & 64.3 & 74.7 & 77.5 & 35.6 & 53.5 & 57.7 \\
\midrule
\multicolumn{10}{@{}l}{\textbf{Qwen3-0.6B}} \\
Full & 100.0 & 100.0 & 100.0 & 59.6 & 71.7 & 74.5 & 28.9 & 45.6 & 50.0 \\
\cmidrule(lr){1-10}
Token Drop & 100.0 & 100.0 & 100.0 & 81.6 & 98.5 & 99.5 & 58.0 & 92.5 & 96.2 \\
MFT & 99.9 & 100.0 & 100.0 & 89.4 & 95.1 & 96.0 & \textbf{75.7} & 87.5 & 90.8 \\
\cmidrule(lr){1-10}
SeDo & 99.9 & 99.9 & 100.0 & \textbf{93.4} & \textbf{99.7} & \textbf{99.8} & 73.8 & \textbf{99.4} & \textbf{99.7} \\
Full-fresh & 100.0 & 100.0 & 100.0 & 58.0 & 68.2 & 70.6 & 26.7 & 38.5 & 42.7 \\
\midrule
\multicolumn{10}{@{}l}{\textbf{Gemma3-1B}} \\
Full & 100.0 & 100.0 & 100.0 & 47.4 & 55.3 & 58.2 & 17.0 & 27.2 & 30.6 \\
\cmidrule(lr){1-10}
Token Drop & 100.0 & 100.0 & 100.0 & 80.7 & 95.8 & 98.5 & 46.8 & 81.9 & 93.6 \\
MFT & 99.9 & 99.9 & 99.9 & \textbf{87.3} & 92.1 & 93.8 & \textbf{61.6} & 75.9 & 79.3 \\
\cmidrule(lr){1-10}
SeDo & 100.0 & 100.0 & 100.0 & 85.2 & \textbf{97.9} & \textbf{99.1} & 59.3 & \textbf{94.3} & \textbf{98.3} \\
Full-fresh & 100.0 & 100.0 & 100.0 & 53.6 & 63.0 & 65.9 & 24.6 & 38.1 & 41.0 \\
\bottomrule
\end{tabular}
\caption{Quickselect test performance (\%). Full-fresh trains on five times as many distinct questions. Bold marks the best OOD result among the other methods, and italics mark Full-fresh results that match or exceed it.}
\label{tab:quickselect-generalization-all}
\end{table}
\clearpage
\begin{table}[ht]
\centering
\fontsize{9}{11}\selectfont
\setlength{\tabcolsep}{3pt}
\renewcommand{\arraystretch}{1.08}
\begin{tabular}{@{}l@{\hspace{10pt}}lll@{\hspace{14pt}}lll@{\hspace{14pt}}lll@{}}
\toprule
\multicolumn{10}{c}{GSM-$\infty$} \\
$H$ & \multicolumn{3}{@{}l}{$16\leq H<26$} & \multicolumn{3}{@{}l}{$26\leq H<41$} & \multicolumn{3}{@{}l}{$41\leq H<61$} \\
\cmidrule(lr){2-4}\cmidrule(lr){5-7}\cmidrule(l){8-10}
Method & p@1 & p@8 & p@16 & p@1 & p@8 & p@16 & p@1 & p@8 & p@16 \\
\midrule
\multicolumn{10}{@{}l}{\textbf{Qwen3-1.7B}} \\
Full & 99.3 & 99.5 & 99.5 & 92.4 & 95.5 & 96.0 & 43.9 & 56.5 & 59.6 \\
\cmidrule(lr){1-10}
Token Drop & 99.9 & 99.9 & 99.9 & \textbf{97.0} & \textbf{98.6} & \textbf{98.8} & 46.0 & 58.6 & 61.2 \\
MFT & 98.9 & 99.4 & 99.5 & 91.8 & 95.8 & 96.6 & 53.5 & 72.6 & 76.4 \\
\cmidrule(lr){1-10}
SeDo & 99.6 & 99.7 & 99.8 & \textbf{97.0} & \textbf{98.6} & 98.7 & \textbf{66.2} & \textbf{83.1} & \textbf{86.6} \\
Full-fresh & 99.8 & 99.9 & 99.9 & \textit{97.4} & \textit{99.0} & \textit{99.2} & \textit{69.6} & \textit{86.4} & \textit{89.3} \\
\midrule
\multicolumn{10}{@{}l}{\textbf{Qwen3-0.6B}} \\
Full & 99.1 & 99.4 & 99.5 & 91.6 & 95.7 & 96.5 & 42.2 & 58.9 & 63.1 \\
\cmidrule(lr){1-10}
Token Drop & 98.8 & 99.3 & 99.4 & 92.7 & 96.4 & 97.0 & 44.9 & 65.0 & 69.6 \\
MFT & 98.6 & 99.3 & 99.4 & 92.0 & 95.9 & 96.8 & 46.5 & 67.0 & 72.0 \\
\cmidrule(lr){1-10}
SeDo & 99.5 & 99.7 & 99.8 & \textbf{97.0} & \textbf{98.6} & \textbf{98.9} & \textbf{58.9} & \textbf{75.3} & \textbf{79.4} \\
Full-fresh & 99.8 & 99.9 & 99.9 & \textit{97.3} & \textit{98.9} & \textit{99.1} & \textit{59.3} & \textit{77.4} & \textit{81.1} \\
\midrule
\multicolumn{10}{@{}l}{\textbf{Gemma3-1B}} \\
Full & 98.7 & 99.2 & 99.3 & 86.1 & 91.1 & 91.8 & 21.4 & 29.2 & 31.3 \\
\cmidrule(lr){1-10}
Token Drop & 97.6 & 98.7 & 98.9 & 78.9 & 86.3 & 87.9 & 6.9 & 12.4 & 14.7 \\
MFT & 98.5 & 99.2 & 99.4 & 79.5 & 86.8 & 88.2 & 6.8 & 12.3 & 14.1 \\
\cmidrule(lr){1-10}
SeDo & 99.6 & 99.8 & 99.8 & \textbf{93.8} & \textbf{97.4} & \textbf{98.0} & \textbf{32.2} & \textbf{47.1} & \textbf{53.0} \\
Full-fresh & 99.7 & 99.8 & 99.9 & 91.3 & 96.6 & 97.5 & 22.8 & 36.7 & 41.0 \\
\bottomrule
\end{tabular}
\caption{GSM-$\infty$ test performance (\%). Full-fresh trains on five times as many distinct questions. Bold marks the best OOD result among the other methods, and italics mark Full-fresh results that match or exceed it.}
\label{tab:gsm-generalization-all}
\end{table}
\FloatBarrier

\paragraph{Errors on harder Quickselect problems.}
To understand the large gap between p@1 and p@16 on Quickselect problems with $300 \le H < 380$,
we inspect the 16 sampled solutions of SeDo with Qwen3-1.7B for each of the 1,000 test problems.
These problems require CoTs with hundreds of steps,
so a small error in one step can make the answer off by a few ranks,
while other samples of the same problem give the correct answer.
Among the 3,985 incorrect samples,
$96.7\%$ return an element one rank away from the target,
and $98.4\%$ are within three ranks.
For example, on a problem asking for the 24th-smallest element (423),
greedy decoding returns the 23rd-smallest element (367),
whereas 10 of 16 samples return the correct answer.

\FloatBarrier
\section{Self-generated CoT details}
\label{app:continued-training-setup}

\paragraph{Setup.}
We start from the Qwen3-0.6B Full checkpoint after 80,000 SFT updates.
For each task, we draw fresh problems from its easier OOD range,
separate from the training and evaluation questions.

\paragraph{Self-generated data.}
The Full SFT checkpoint solves each problem
with temperature $1$ and top-$p$ $1$,
using up to eight attempts and keeping the first solution that passes the checks.
In Quickselect, the answer and terminal array must be correct,
and the trace must be parsable with at least one partition operation.
In Maze, the trace must be parsable, every search event must refer to an open cell inside the maze,
and the trace must end in a shortest path.
In GSM-$\infty$, we require the correct final integer and at least one arithmetic step.
Each generated calculation must give the correct variable value using inputs in the problem
or already established in the prefix.
Problems without an accepted solution are discarded, 
and we train Full and SeDo on the same set of accepted solutions.

\paragraph{Continued training.}
Both methods start from the Full SFT checkpoint
and train on copies of the accepted solutions.
Full uses eight complete copies. SeDo keeps four copies complete,
and in the rest omits each step independently with probability $0.3$.
We train for 20,000 updates with a fresh optimizer, using the batch and pack sizes in
Table~\ref{tab:generalization-training-settings}, a learning rate of $5\times10^{-6}$,
1,000 warmup updates, and cosine decay to $10\%$ of the peak.
Table~\ref{tab:continued-training} reports greedy accuracy and p@16 for the final checkpoint.
The harder OOD Maze test set has 3,000 problems with $500\leq H<800$, 500 in each 50-unit interval of $H$.

\section{RL details}
\label{app:rl}

We also test whether SeDo's advantage remains after RL.
Starting from the Qwen3-0.6B Full and SeDo checkpoints after 80,000 SFT updates,
we run GRPO~\citep{shao2024deepseekmath} on fresh problems from the easier OOD range,
without omitting or masking steps.

\paragraph{RL training.}
Each run has 1,000 updates, each with 16 problems
and eight completions per problem (128 completions per update). 
We use a learning rate of $2\times10^{-6}$ with 50 warmup updates
and a constant rate afterward,
AdamW with weight decay $0.03$, $\beta_1=0.9$, $\beta_2=0.98$,
and $\epsilon=10^{-6}$, gradient clipping at $1.0$,
no KL penalty, and bfloat16 precision.

\paragraph{RL rollouts and rewards.}
Rollouts use temperature $1$ and top-$p$ $1$. We use an 8,192-token context
with at most 7,168 completion tokens for Quickselect and 6,144 for Maze.
For GSM-$\infty$, we use a 4,096-token context with at most 1,536 completion tokens.
In Quickselect, the reward is $1$ if both the selected value
and the terminal array are correct, and $0$ otherwise.
In Maze, a valid final path earns $1$, plus $0.5$ if it is also shortest.
A correct final integer earns $1$ in GSM-$\infty$. Other answers earn $0$.
Both methods use the same 16,000 prompts per task.

\paragraph{Results.}
Table~\ref{tab:grpo-final} reports test accuracy at the final checkpoint.
SeDo outperforms Full on OOD problems for all three tasks under both metrics.
For example, it improves p@16 from $37.9\%$ to $63.0\%$ on Maze
and from $64.3\%$ to $99.8\%$ on Quickselect.

\begin{table}[H]
\centering\small
\setlength{\tabcolsep}{5pt}
\begin{tabular}{@{}lllrrrr@{}}
\toprule
 & & & \multicolumn{2}{c}{Full} & \multicolumn{2}{c}{SeDo} \\
\cmidrule(lr){4-5}\cmidrule(l){6-7}
Task & Split & $H$ & p@1 & p@16 & p@1 & p@16 \\
\midrule
GSM-$\infty$ & RL ID & $[26,41)$ & 92.6 & 96.7 & \textbf{97.1} & \textbf{99.0} \\
 & OOD & $[41,61)$ & 47.5 & 67.7 & \textbf{60.1} & \textbf{80.2} \\
\midrule
Maze & RL ID & $[200,500)$ & \textbf{85.9} & 94.2 & 82.7 & \textbf{97.6} \\
 & OOD & $[500,800)$ & 19.5 & 37.9 & \textbf{24.4} & \textbf{63.0} \\
\midrule
Quickselect & RL ID & $[140,300)$ & 69.4 & 83.3 & \textbf{94.4} & \textbf{99.9} \\
 & OOD & $[300,380)$ & 40.7 & 64.3 & \textbf{76.5} & \textbf{99.8} \\
\bottomrule
\end{tabular}
\caption{Qwen3-0.6B test accuracy (\%) after 1,000 GRPO updates. RL ID denotes the difficulty range used for GRPO. OOD lies beyond both training ranges. We report greedy accuracy (p@1) and p@16. Quickselect scores the selected value.}
\label{tab:grpo-final}
\end{table}

\FloatBarrier
\section{Analysis details}
\label{app:analysis}\label{app:complete-history-complexity}
This appendix gives details and results for all three models for the analyses in \S\ref{sec:understanding}.
All analyses on OOD problems compare Full and SeDo on the same questions,
using the 80k SFT checkpoints.

\subsection{Errors in GSM-$\infty$ solutions}\label{app:free-errors}
Each CoT line computes one variable from earlier ones.
We call a solution incorrect if it has at least one incorrect value,
and classify it by its first incorrect value:
the formula is correct but an input was never computed (Skipped),
the formula is correct and all inputs appear correctly in the CoT (Inputs correct),
the formula is incorrect (Mismatch),
or the line cannot be parsed (Unparsable).
Table~\ref{tab:free-errors} lists the counts of each type
in greedy OOD solutions for the three models (\S\ref{subsec:free_errors}).

\begin{table}[H]
\centering\small
\setlength{\tabcolsep}{5pt}
\begin{tabular}{@{}llrrrrr@{}}
\toprule
Model & Method & Incorrect & Skipped & Inputs correct & Mismatch & Unparsable \\
\midrule
Qwen3-1.7B & Full & 4,976 & 2,334 & 2,162 & \textbf{469} & 11 \\
 & SeDo & \textbf{2,903} & \textbf{756} & \textbf{1,582} & 560 & \textbf{5} \\
\midrule
Qwen3-0.6B & Full & 5,169 & 2,306 & 2,541 & \textbf{312} & 10 \\
 & SeDo & \textbf{3,498} & \textbf{1,124} & \textbf{1,829} & 542 & \textbf{3} \\
\midrule
Gemma3-1B & Full & 7,166 & 5,294 & 1,681 & \textbf{178} & \textbf{13} \\
 & SeDo & \textbf{5,842} & \textbf{4,208} & \textbf{1,212} & 404 & 18 \\
\bottomrule
\end{tabular}
\caption{Errors in greedy solutions to 14,000 OOD GSM-$\infty$ problems, classified by the first incorrect value. The four error types sum to Incorrect. Bold marks the lower count for each model.}
\label{tab:free-errors}
\end{table}

\subsection{Predicting from complete CoT prefixes}\label{app:complete_cot_prefix}

\paragraph{Prediction from complete prefixes.}
On GSM-$\infty$, a calculation is correct if the greedy prediction for every result
token matches under teacher forcing.
On Quickselect, we sample one partition state per question with a fixed seed,
give the complete prefix up to that state, and count the generated state as correct
if it matches that state or a later one.
On Maze, the model generates the entire path after the complete search trace,
which is correct if the path is valid.
Table~\ref{tab:complete-history-complexity} shows the results.

\begin{table}[H]
\centering\small
\setlength{\tabcolsep}{5pt}
\begin{tabular}{@{}llrrr@{}}
\toprule
Model & Method & GSM-$\infty$ & Quickselect & Maze \\
\midrule
Qwen3-1.7B & Full & 97.5 & 85.6 & 63.3 \\
 & SeDo & 98.7 & 90.5 & 66.2 \\
\midrule
Qwen3-0.6B & Full & 97.1 & 83.0 & 54.5 \\
 & SeDo & 98.2 & 90.3 & 58.7 \\
\midrule
Gemma3-1B & Full & 95.1 & 86.9 & 50.0 \\
 & SeDo & 97.1 & 90.1 & 53.9 \\
\bottomrule
\end{tabular}
\caption{Accuracy (\%) from complete prefixes on OOD problems. The targets are the arithmetic result, the next partition state, and the full path, respectively.}
\label{tab:complete-history-complexity}
\end{table}

\paragraph{Value-cache probes.}
We probe the operands of additions that sum two or more distinct variables computed in earlier lines.
We split OOD GSM-$\infty$ problems into training, validation, and test sets (approximately 80/10/10),
keeping all references from the same problem in the same set.
At each operand reference, we take each layer's value-cache vector
at the last token of the variable name.
Three linear classifiers predict the hundreds, tens and units digits. We train with Adam
at $0.001$ for up to 300 epochs. 
A prediction is correct only if all digits are correct. 

\begin{table}[H]
\centering\small
\setlength{\tabcolsep}{5pt}
\begin{tabular}{@{}llcccc@{}}
\toprule
 &  &  &  & \multicolumn{2}{c}{Model accuracy on additions (\%)} \\
\cmidrule(l){5-6}
 &  &  & Probe & probe decodes & probe misses \\
Model & Method & Layer & accuracy (\%) & all operands & an operand \\
\midrule
Qwen3-1.7B & Full & 14 & 92.6 & 96.7 & 92.1 \\
 & SeDo & 14 & 97.0 & 97.7 & 90.4 \\
\midrule
Qwen3-0.6B & Full & 10 & 84.2 & 97.5 & 90.2 \\
 & SeDo & 14 & 87.1 & 98.2 & 91.4 \\
\midrule
Gemma3-1B & Full & 15 & 84.9 & 94.6 & 81.0 \\
 & SeDo & 15 & 91.6 & 95.7 & 86.8 \\
\bottomrule
\end{tabular}
\caption{Accuracy (\%) of value-cache probes on OOD GSM-$\infty$, and the model's accuracy on additions, split by whether the probe decodes all operands.}
\label{tab:attention-v-probe}
\end{table}

\FloatBarrier
\subsection{Predicting from incomplete CoT prefixes}
\label{app:value-probing}

\paragraph{Deleting needed and unrelated steps.}
For each OOD problem, we randomly choose one target step in the correct CoT
and compare predictions from three prefixes:
the complete prefix, the prefix with needed steps deleted,
and the prefix with the same number of unrelated steps deleted.
All models and methods use the same targets and deletions.

On GSM-$\infty$, the target is a calculation other than the first.
The needed deletion removes the calculation of one of its operands,
and the unrelated deletion removes the nearest calculation
whose result the target does not need, even through other calculations.
We give the target calculation up to its last equals sign
and check whether the model predicts the result.

On Quickselect, the target is a partition state.
Its new active range depends on how many elements of the current partition
go to the side that contains the target rank.
The needed deletion removes four of these L or R decisions,
and the unrelated deletion removes four decisions of the same side
from the most recent earlier partition with at least four decisions.
The model then generates the next state,
which is correct if it matches the target state or a later correct state.

On Maze, the target is a cell on the solution path,
excluding the start and the last four cells.
We give the path up to the previous cell
and check whether the model predicts the target cell.
The needed deletion removes the \texttt{create} and \texttt{close} events
of the previous and target cells,
and the unrelated deletion removes those of two random cells off the path.

We keep only targets for which both deletions are possible,
giving 5,153 GSM-$\infty$, 2,459 Quickselect, and 4,392 Maze cases.
Table~\ref{tab:targeted-history} shows the results.

\begin{table}[H]
\centering\small
\setlength{\tabcolsep}{5pt}
\begin{tabular}{@{}llrrrrrrrrr@{}}
\toprule
 &  & \multicolumn{3}{c}{GSM-$\infty$} & \multicolumn{3}{c}{Quickselect} & \multicolumn{3}{c}{Maze} \\
Model & Method & Compl. & Unrel. & Need. & Compl. & Unrel. & Need. & Compl. & Unrel. & Need. \\
\midrule
Qwen3-1.7B & Full & 97.1 & 97.7 & 11.0 & 80.9 & 67.5 & 0.1 & 97.8 & 97.7 & 64.1 \\
 & SeDo & 98.6 & 98.9 & 83.5 & 87.0 & 90.3 & 74.3 & 98.1 & 98.0 & 97.2 \\
\midrule
Qwen3-0.6B & Full & 96.7 & 97.4 & 10.1 & 77.6 & 69.9 & 0.2 & 96.4 & 96.7 & 61.2 \\
 & SeDo & 97.9 & 98.5 & 81.4 & 88.0 & 89.0 & 76.0 & 97.1 & 96.9 & 96.1 \\
\midrule
Gemma3-1B & Full & 93.5 & 95.5 & 7.4 & 81.3 & 69.9 & 0.0 & 96.9 & 97.1 & 80.5 \\
 & SeDo & 96.0 & 97.1 & 73.1 & 85.6 & 84.3 & 72.9 & 96.9 & 96.9 & 96.5 \\
\bottomrule
\end{tabular}
\caption{Accuracy (\%) on OOD problems from the complete prefix (Compl.), and after deleting unrelated (Unrel.) or needed (Need.) steps of the same size.}
\label{tab:targeted-history}
\end{table}

\paragraph{Probing omitted values.}
We next train linear probes to test whether SeDo models compute omitted values in their hidden states.
To separate implicit reasoning from generalization,
we generate new GSM-$\infty$ problems within the training range ($16\leq H<26$).
For each problem, we select a calculation, which computes a variable $U$,
and take the first variable $V$ on its right-hand side.
We change the input numbers so that $V$ takes values from 10 to 29,
keeping only variants where its value differs from that of $U$.
The calculation structure and question wording stay the same.
For each variant, we create two CoTs:
one with $V$'s calculation and one without it.
We use 20k training instances and 500 each for validation and test,
balanced across the values of $V$.

We keep the Full and SeDo model weights fixed
and take the hidden state after each Transformer block
at the last equals sign of $U$'s calculation, for example, the second equals sign in \texttt{U = V * 2 =}.
We train a separate linear probe for each layer, model,
and condition (with or without $V$'s calculation)
to predict the value of $V$.
We standardize each hidden-state dimension using its mean and standard deviation
on the probe's training data,
train with Adam at a learning rate of $0.001$ for 300 epochs,
and retain the weights with the lowest validation cross-entropy.

\begin{figure}[H]
\centering
\begin{subfigure}[b]{.44\linewidth}
\centering
\includegraphics[width=\linewidth]{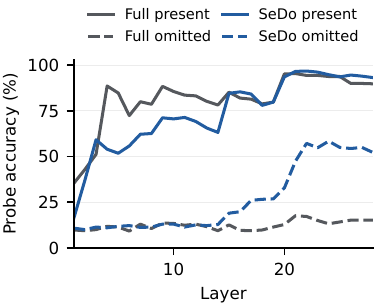}
\caption{Qwen3-0.6B.}
\label{fig:qwen06-value-probe}
\end{subfigure}\hspace{.04\linewidth}
\begin{subfigure}[b]{.44\linewidth}
\centering
\includegraphics[width=\linewidth]{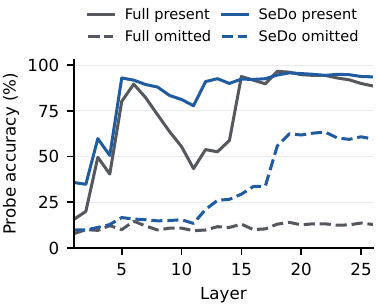}
\caption{Gemma3-1B.}
\label{fig:gemma-value-probe}
\end{subfigure}
\caption{Probe accuracy for predicting $V$ just before the result of a calculation that uses it.
Solid lines show results with $V$'s calculation present; dashed lines show results with it omitted.
}
\label{fig:additional-value-probes}
\end{figure}

Figure~\ref{fig:gsm_probe_curves} shows the results for Qwen3-1.7B,
and Figure~\ref{fig:additional-value-probes} shows those for Qwen3-0.6B and Gemma3-1B.
For both additional models, probes predict omitted values more accurately
from SeDo's hidden states than from Full's,
while accuracy is similar when the calculation is present.

\Needspace{14\baselineskip}
\paragraph{Erasing omitted values.}
To test whether SeDo models use the omitted values,
we erase them from the hidden states.
We use the same problems and the same position as the probes.
In each layer of each model, LEACE~\citep{belrose2023leace}
finds the directions in the hidden state that linearly encode $V$'s value,
and removes them.
Since $V$ takes 20 values, LEACE removes up to 19 directions in each layer.
We fit each transform on unmodified training states and remove these directions
in all layers during the same forward pass, at the last equals sign only.
As a baseline, we instead remove the same number of random directions in each layer,
averaged over five random seeds.
We then give the model the correct CoT up to the calculation of $U$,
e.g., \texttt{U = V * 2 =},
and check whether it predicts every token of the correct value of $U$ under teacher forcing
on the 500 test problems.

Table~\ref{tab:leace} shows the results.
Erasing $V$ with LEACE reduces SeDo's accuracy on $U$
by $6.8$, $11.2$, and $15.6$ points for Qwen3-1.7B, Qwen3-0.6B, and Gemma3-1B,
whereas erasing the same number of random directions reduces it by at most $0.4$ points.
This suggests that SeDo models use the implicitly computed values to predict later steps.

We also train a new probe on the hidden states after erasure.
It still predicts the omitted value of $V$ in $39.4\%$ of SeDo cases
and $13.6\%$ of Full cases for Qwen3-1.7B.
This is likely because we fit each layer's LEACE on the original hidden states.
Once earlier layers are erased, later layers receive different inputs
and can encode $V$ again in directions that LEACE does not remove.

\begin{table}[H]
\centering\small
\setlength{\tabcolsep}{5pt}
\begin{tabular}{@{}llrrrrr@{}}
\toprule
 &  & \multicolumn{2}{c}{Probe predicts $V$} & \multicolumn{3}{c}{Model predicts $U$} \\
\cmidrule(lr){3-4}\cmidrule(l){5-7}
Model & Method & None & LEACE & None & Random & LEACE \\
\midrule
Qwen3-1.7B & Full & 14.8 & 13.6 & 0.8 & 0.8 & 0.4 \\
 & SeDo & 60.0 & 39.4 & 99.2 & 99.2 & 92.4 \\
\midrule
Qwen3-0.6B & Full & 13.0 & 13.6 & 0.2 & 0.3 & 0.8 \\
 & SeDo & 58.4 & 42.0 & 99.4 & 99.3 & 88.2 \\
\midrule
Gemma3-1B & Full & 9.8 & 12.4 & 0.0 & 0.1 & 0.2 \\
 & SeDo & 61.8 & 51.6 & 99.0 & 98.6 & 83.4 \\
\bottomrule
\end{tabular}
\caption{Accuracy (\%) on 500 ID GSM-$\infty$ problems with $V$'s calculation omitted. None: no erasure. Random: removing the same number of random directions. LEACE: erasing $V$.}
\label{tab:leace}
\end{table}

\FloatBarrier
\Needspace{14\baselineskip}
\section{Looped language model results}
\label{app:looped-transformers}

\subsection{Experimental setup}
\label{app:looping-setup}

\paragraph{Models.}
We use pretrained recurrent TinyLlama and OLMo~\citep{mcleish2025teaching}
at $R\in\{1,2,4,8\}$ loops, and Ouro-1.4B and Ouro-2.6B~\citep{zhu2025scaling}
at $R\in\{1,2,3,4\}$.
For TinyLlama and OLMo, we average accuracy over three runs
with different random initial hidden states. 

\paragraph{Answer-only arithmetic.}
We give the model an arithmetic expression and ask it to return the answer
without writing out the calculations.
For example, $((3+4)\times2)-5$ requires three calculations, but the model
should output just \texttt{9}.
This tests how many calculations it can perform internally.
We call the number of calculations the expression's \emph{depth}.
We generate 300 expressions for each depth from 1 to 8.
Half use addition and subtraction, and half also include multiplication.
The calculations form a chain: in the example above, we first get 7,
then multiply it by 2 to get 14, and finally subtract 5 to get 9.
All intermediate and final answers are between 0 and 99.
Each prompt includes three examples showing an expression and its answer (3-shot).
The per-model figures show depths 1--3,
and the cross-model comparisons average over depths 2--4.

\paragraph{CoT single-step reasoning.}
We test whether the model can correctly perform one calculation within a CoT.
We provide the question and all correct steps before that calculation.
For example, suppose these steps establish that there are three parrots and two owls,
and the next step adds them together. We test three versions:
\begin{itemize}
    \item \emph{Step-value:} give \texttt{total = parrots + owls =}
    and ask the model to complete it with \texttt{5}.
    \item \emph{Next-step:} give \texttt{total =}
    and ask the model to complete the calculation, e.g., \texttt{parrots + owls = 5}.
    \item \emph{Numbers given directly:} give \texttt{3 + 2 =} as a standalone question
    and ask for \texttt{5}. These are the single-step expressions in \S\ref{subsec:looped-transformers}.
\end{itemize}
We use 360 GSM-$\infty$ problems requiring 2--4 calculations,
with all numbers between 0 and 99.
We test one calculation per problem that uses a result from an earlier step. For next-step
generation we grade the final integer of the generated calculation.
Each prompt uses one example because of the context window limit. 

\paragraph{Inference.}
We use the official Hugging Face implementations with bfloat16 precision and greedy decoding.

\subsection{Additional results}

\begin{figure}[H]
\centering
\begin{minipage}[c]{.64\linewidth}
\begin{subfigure}{.49\linewidth}
\centering\includegraphics[width=\linewidth]{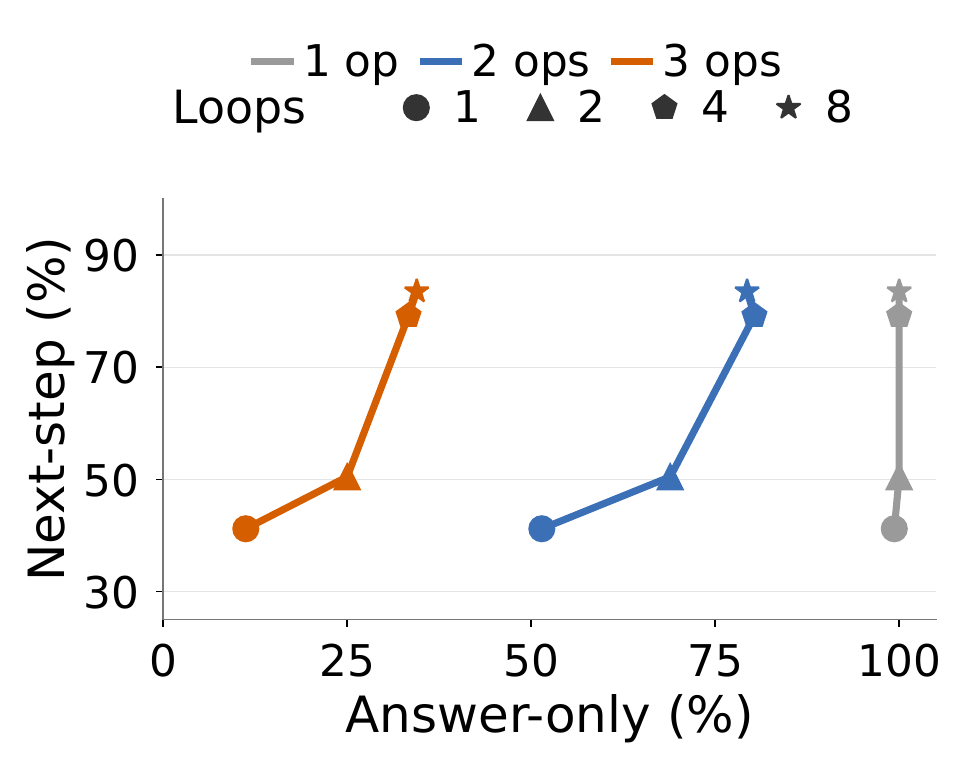}
\caption{OLMo, next step.}
\end{subfigure}\hfill
\begin{subfigure}{.49\linewidth}
\centering\includegraphics[width=\linewidth]{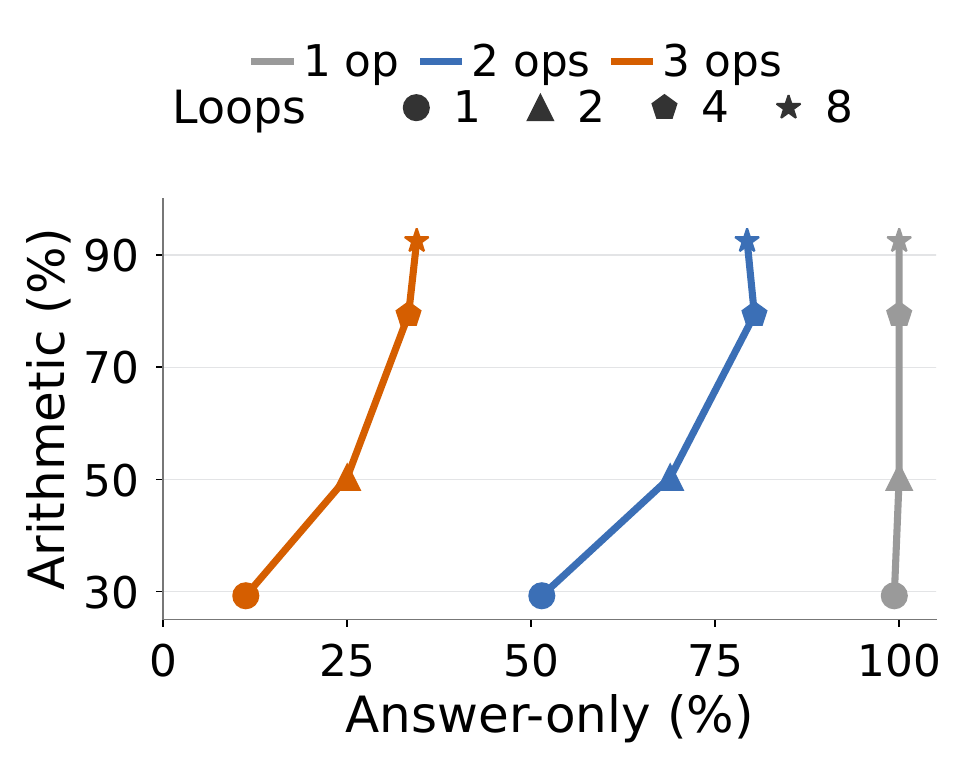}
\caption{OLMo, step value.}
\end{subfigure}
\par\smallskip
\begin{subfigure}{.49\linewidth}
\centering\includegraphics[width=\linewidth]{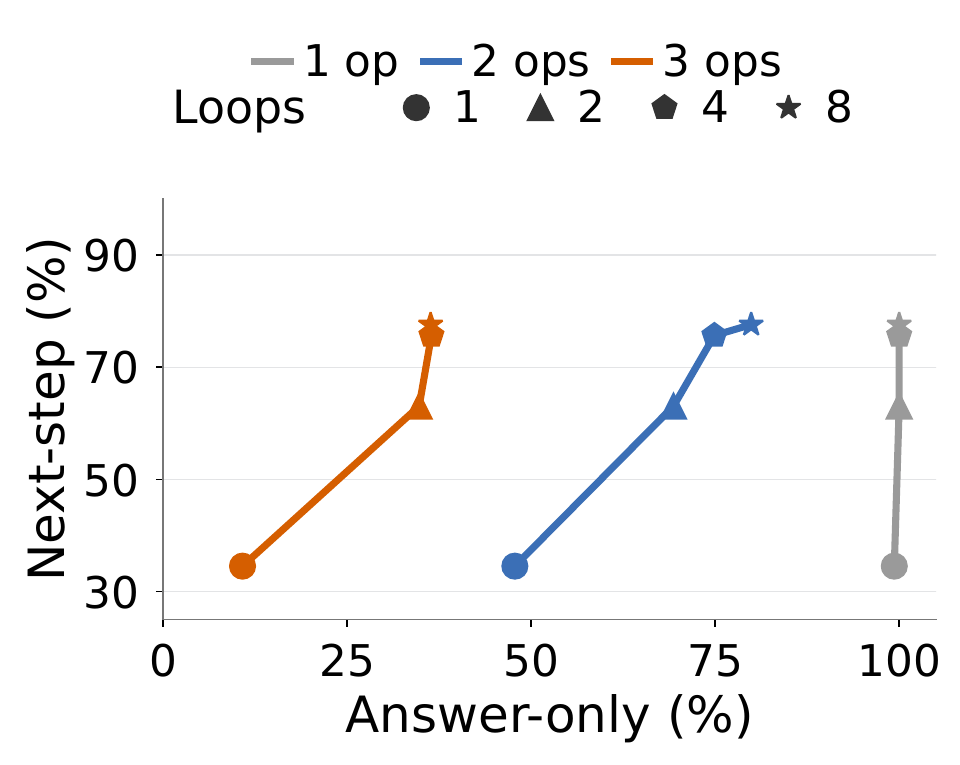}
\caption{TinyLlama, next step.}
\end{subfigure}\hfill
\begin{subfigure}{.49\linewidth}
\centering\includegraphics[width=\linewidth]{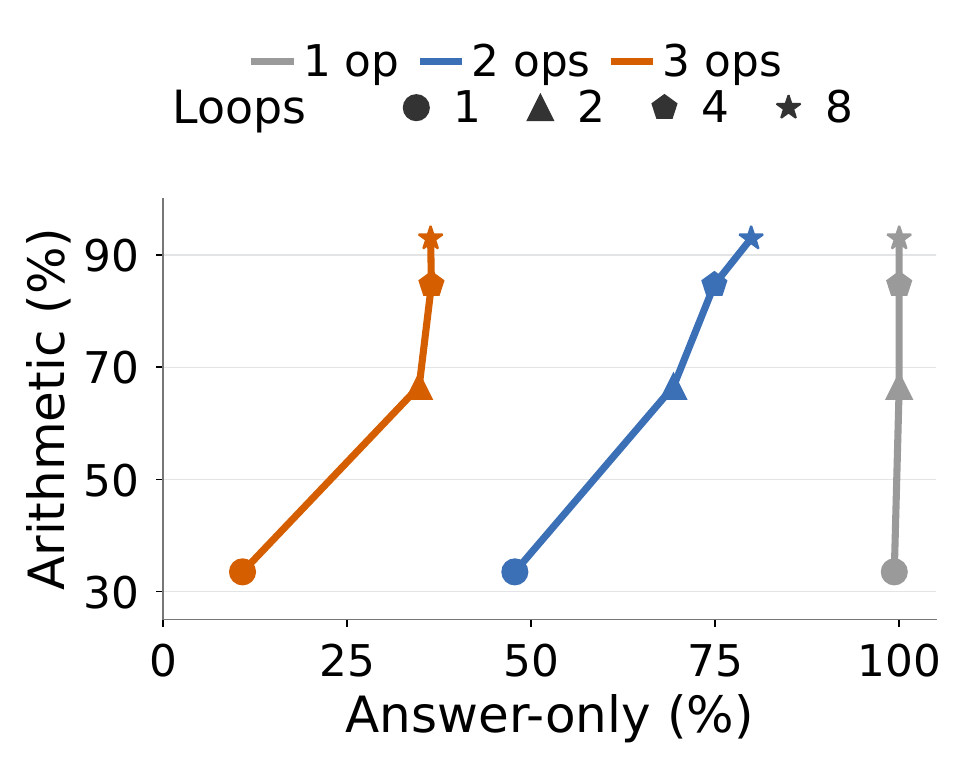}
\caption{TinyLlama, step value.}
\end{subfigure}
\end{minipage}\hfill
\begin{subfigure}[c]{.34\linewidth}
\centering\includegraphics[width=\linewidth]{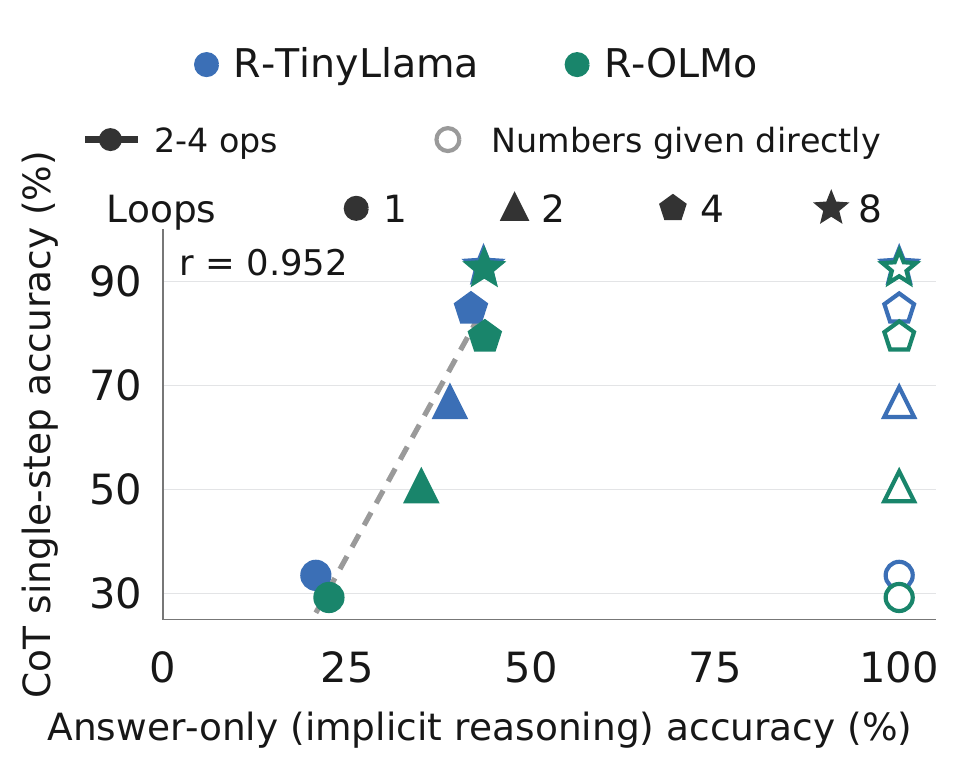}
\caption{Across loop counts ($r=0.952$).}
\end{subfigure}
\caption{CoT next-step and step-value accuracy against answer-only arithmetic accuracy across loop counts for recurrent TinyLlama and OLMo. The right panel relates step-value accuracy to answer-only accuracy on 2--4 calculations across models and loop counts (Pearson correlation).}
\label{fig:looping-additional}\label{fig:looping-families}
\end{figure}

\begin{figure}[H]
\centering
\begin{minipage}[c]{.64\linewidth}
\begin{subfigure}{.49\linewidth}
\centering\includegraphics[width=\linewidth]{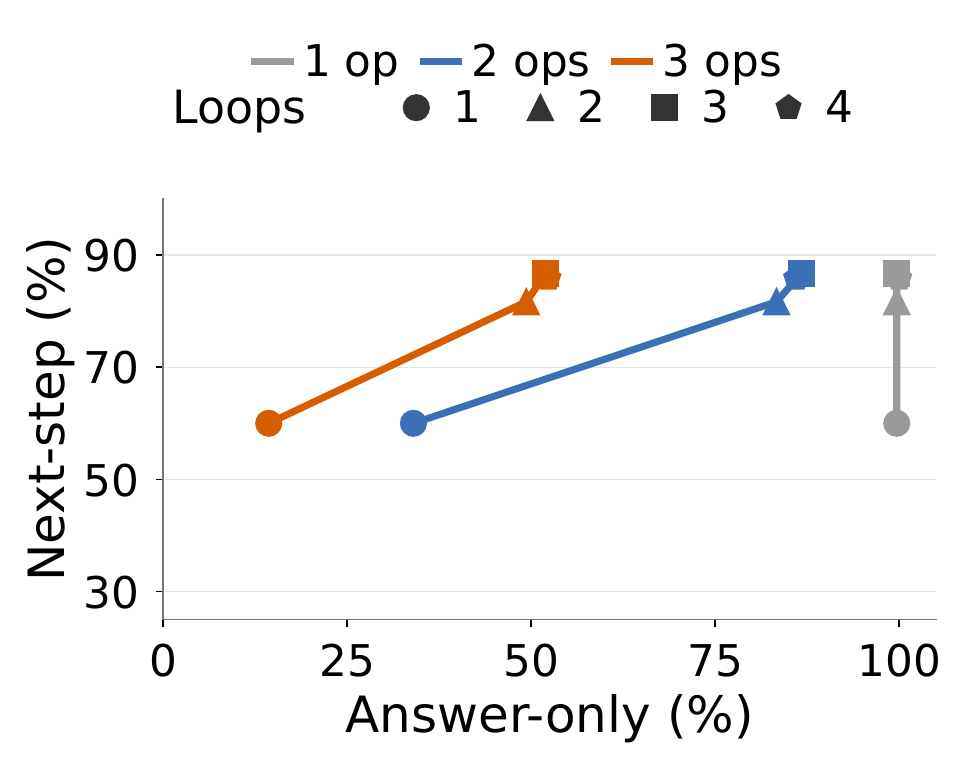}
\caption{Ouro-1.4B, next step.}
\end{subfigure}\hfill
\begin{subfigure}{.49\linewidth}
\centering\includegraphics[width=\linewidth]{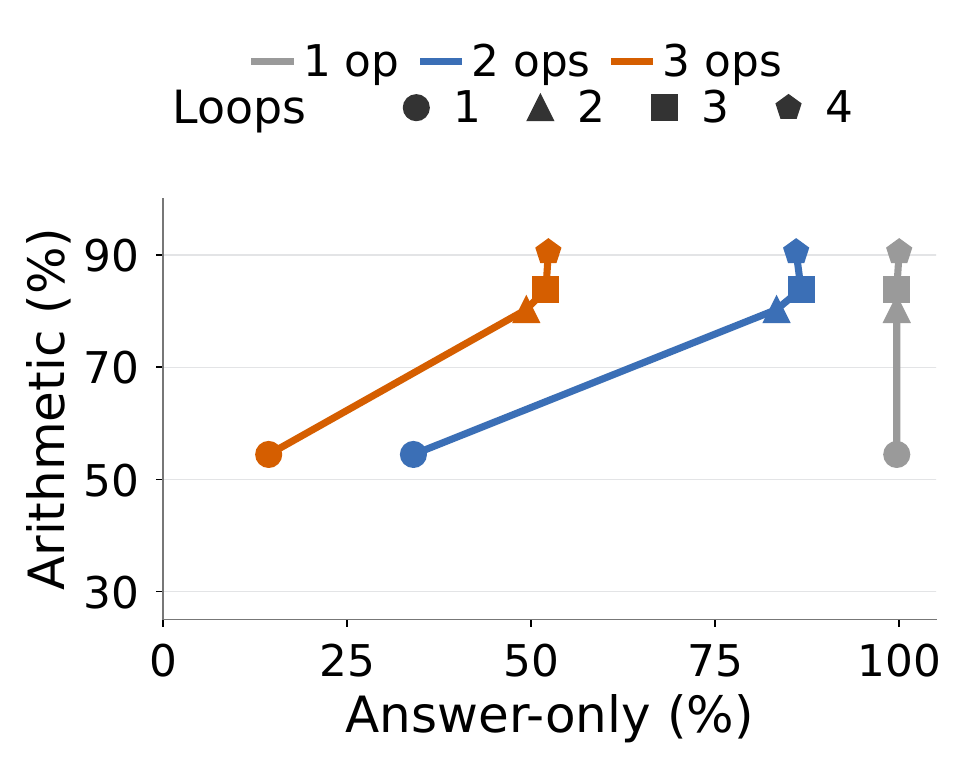}
\caption{Ouro-1.4B, step value.}
\end{subfigure}
\par\smallskip
\begin{subfigure}{.49\linewidth}
\centering\includegraphics[width=\linewidth]{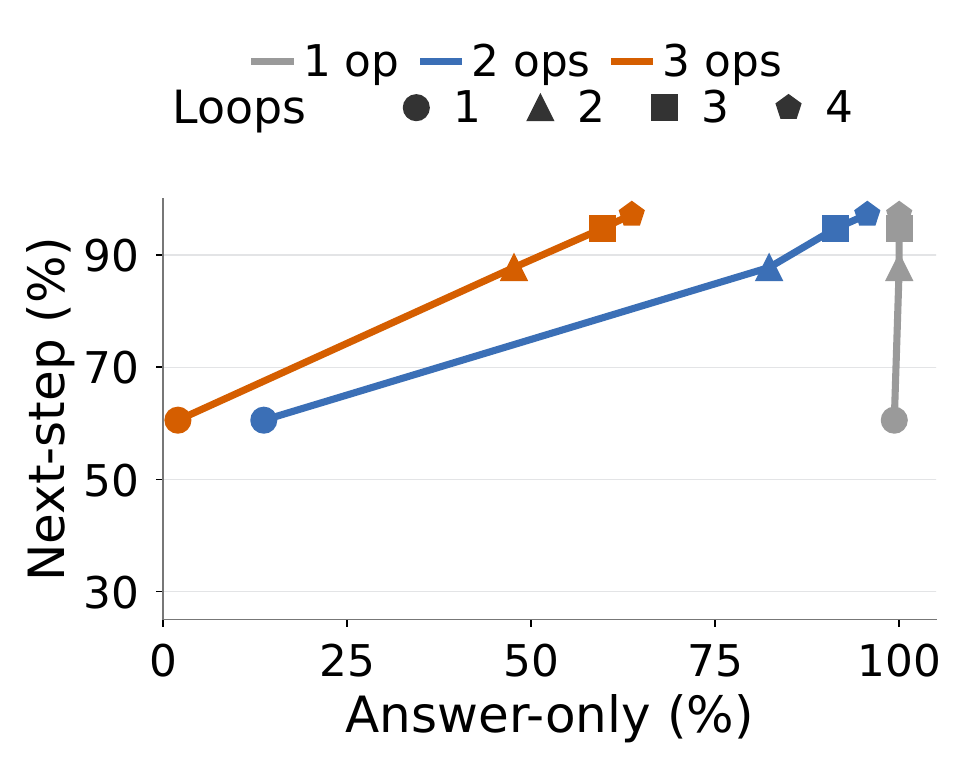}
\caption{Ouro-2.6B, next step.}
\end{subfigure}\hfill
\begin{subfigure}{.49\linewidth}
\centering\includegraphics[width=\linewidth]{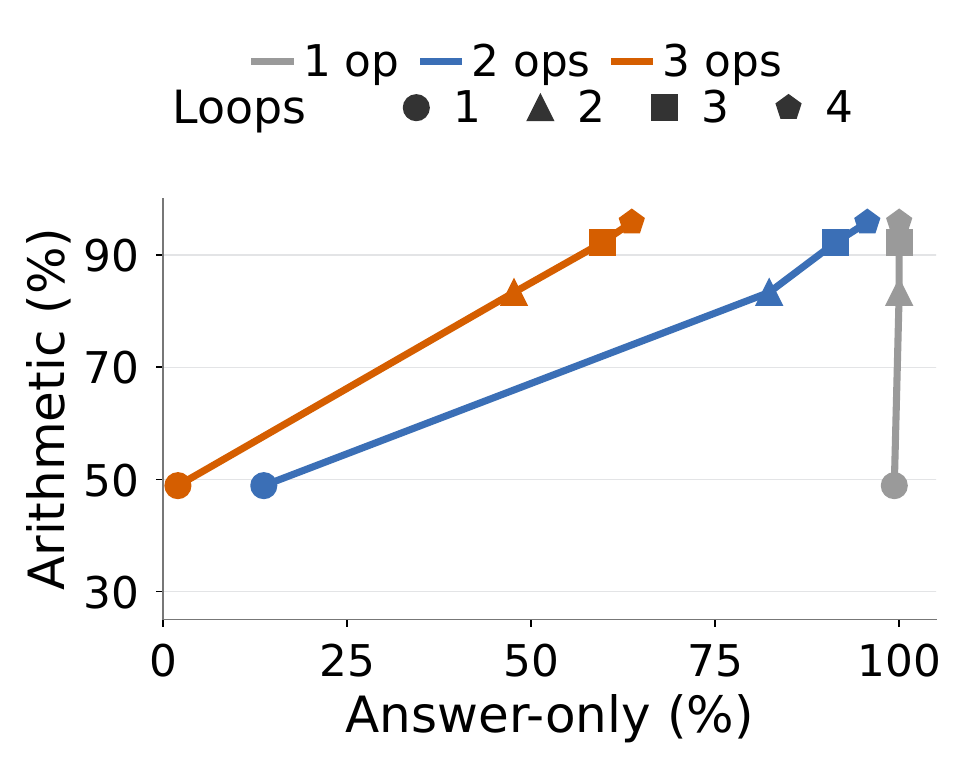}
\caption{Ouro-2.6B, step value.}
\end{subfigure}
\end{minipage}\hfill
\begin{subfigure}[c]{.34\linewidth}
\centering\includegraphics[width=\linewidth]{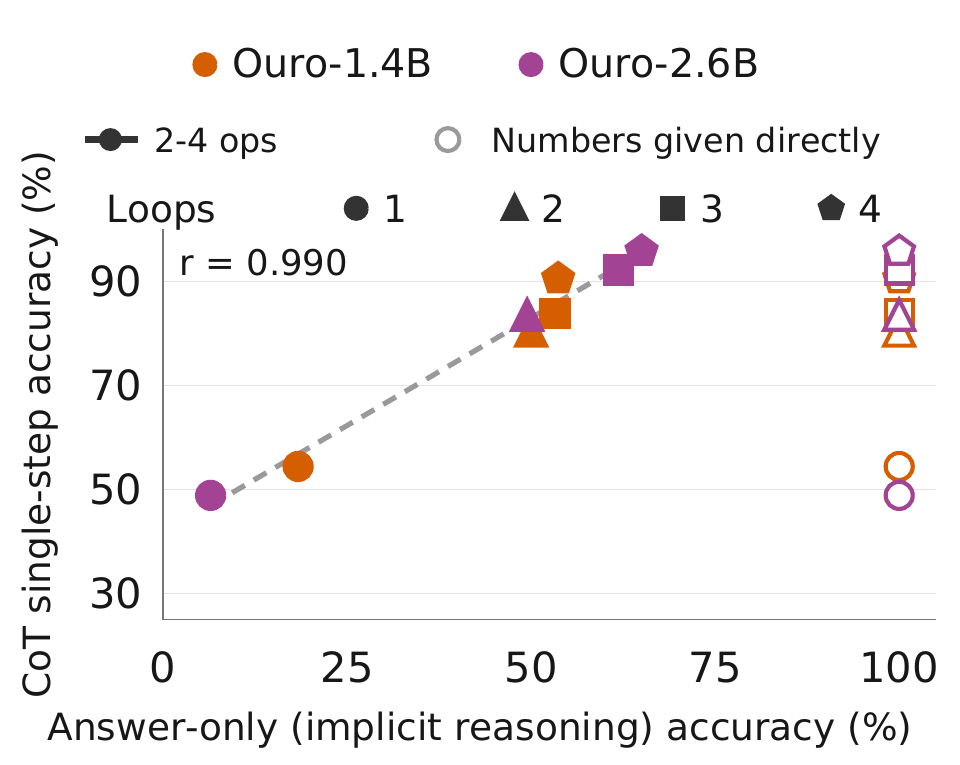}
\caption{Across loop counts ($r=0.990$).}
\end{subfigure}
\caption{CoT next-step and step-value accuracy against answer-only arithmetic accuracy across loop counts for Ouro-1.4B and Ouro-2.6B. The right panel relates step-value accuracy to answer-only accuracy on 2--4 calculations across models and loop counts (Pearson correlation).}
\label{fig:looping-ouro-additional}
\end{figure}

\Needspace{10\baselineskip}
\section{MATH experiment}
\label{app:math}

We test whether SeDo also applies to mathematical problems with free-form solutions.
We train Gemma3-1B-PT for 1k updates on levels 1--3 of the MATH training set~\citep{hendrycks2021math},
and evaluate on levels 1--3 (ID) and levels 4--5 (OOD) of the official test set.
We reserve 500 test problems (100 per level) for validation
and report results on the remaining 4,500 problems.
To obtain clearly separated steps,
we ask Qwen3.6-27B to rewrite the training solutions into steps
while preserving their meaning.
Each of the 3,503 training problems has four copies: four complete solutions for Full,
and two complete and two partial copies for SeDo (omission probability $0.3$).
We train with four 2,048-token packs per update, 50 warmup updates and cosine decay.
Table~\ref{tab:math} reports runs with learning rate $3\times10^{-5}$. The base model uses four
examples in the prompt and the fine-tuned models use none. Sampling uses temperature $0.6$ and top-$p=0.95$.

Table~\ref{tab:math} shows that SeDo outperforms Full on both ID and OOD problems,
under both greedy decoding and sampling.
SeDo also achieves higher accuracy than Full at every learning rate we tried
($5 \times 10^{-6}$, $1 \times 10^{-5}$, $3 \times 10^{-5}$, and $5 \times 10^{-5}$).

\begin{table}[H]
\centering
\begin{tabular}{lcc}
\toprule
Method & ID (levels 1--3) & OOD (levels 4--5) \\
\midrule
Base (4-shot) & 2.5 / 23.5 & 1.1 / 10.6 \\
Full & 5.3 / 27.0 & 2.2 / 16.4 \\
SeDo & \textbf{6.1 / 33.2} & \textbf{2.7 / 18.7} \\
\bottomrule
\end{tabular}
\caption{Gemma3-1B-PT test performance (\%, p@1 / p@16) on MATH.}
\label{tab:math}
\end{table}

\end{document}